\documentclass[11pt]{article}
\usepackage[margin=1in]{geometry}
\usepackage{graphicx}
\usepackage{booktabs}
\usepackage{amsmath}
\usepackage[hidelinks]{hyperref}
\title{Geometry Is Not Control: No-Task States and the Assistant Axis}
\author{Changshen Han\\The Chinese University of Hong Kong, Shenzhen}
\date{December 2026}
\begin{document}
\maketitle

\begin{abstract}
Ask a model to do nothing. Before it writes ``Hello'', its residual stream has already chosen a state. We call it the no-task state. Is it the Assistant Axis? Not necessarily: the two overlap geometrically in some families, and geometric overlap with the Assistant Axis does not predict which intervention controls role behavior.

Across four core models (Qwen2.5 0.5B/3B/7B, Llama-3.2-3B) and a nine-model cross-family panel, states under minimal null inputs are linearly separable from task states (LOO 0.96--1.0), survive length matching, and are not the attention sink. Causal evidence is Qwen-scoped: patching the state flips structured code to greeting, with complete task-to-greeting flips at matched overshoot dose in the four core models; on Llama-3B the behavioral patch is null. On three released-Axis models the geometry--behavior relation diverges. Qwen3-32B has near-null mid-layer overlap with the Assistant Axis (mean |cos| 0.027/0.031; read layer -0.051/-0.043), yet the no-task direction flips 16/18 task prompts to greeting and leaves role adherence at 4.89/5, while Assistant-Axis steering leaves 3/18 and lowers role adherence from 5.00 to 2.17. Gemma-2-27B-it shows substantial overlap concentrated in early layers (up to 0.69; mid 0.201/0.244; read layer 0.124/0.143; full precision 0.203/0.246 and 0.127/0.154), but on a unified seven-role battery with full-role judging (standard baseline 5.00; harder-role baseline 3.42) Assistant-Axis steering does not raise role adherence (Axis$-$ 3.17, $p=0.19$; Axis$+$ 3.08; random 2.58), and an earlier role-id-only-judge positive control does not replicate. Llama-3.3-70B-Instruct (4-bit) has low overlap (mid 0.052/0.024; read layer 0.048/0.024) and a flat behavioral profile (hard baseline 3.00, Axis$-$ 2.96, random 3.17; standard baseline 4.56, Axis$+$ 4.50). Geometry is therefore not control: a direction can be geometrically close to a persona axis and still not be that mechanism; interpretability needs behavioral checks. Circuit, gauge, knob and older boundary analyses are in the appendix.
\end{abstract}

\section{Introduction}
\label{sec:intro}

If you send an instruction-tuned LLM an empty message, it will almost certainly respond with something like ``Hello! How can I assist you today?'' This is unsurprising at the level of text. What is surprising is what happens inside.

We find that the model's internal state does not scatter randomly when the task is null. It settles into a specific configuration --- compact, reproducible, and separable from task states with near-perfect linear accuracy (leave-one-out 0.96--1.0). Eight minimal ``nothing'' inputs (the empty string, short English and Chinese greetings, ``Good morning.'', ``Hi there.'') all produce nearly identical internal states, as if eight different roads lead to the same plaza; a separate 18-item diverse-rest set (multilingual greetings, whitespace, emoji, gibberish, punctuation) is used in the confound control. We call this plaza the \emph{no-task state}.

We use the term operationally: it denotes the stable no-task regime at the assistant position, and carries no claim of an attractor or a functional system. We call it a no-task \emph{state} because it behaves like one: it can be entered by the right input, exited by the right input, and --- most importantly --- \emph{installed and removed} by direct intervention on the residual stream.

The no-task state is interesting for three reasons. First, it is \emph{universal}: it appears in every instruction-tuned model we tested, across four families/generations and an 18$\times$ parameter range (0.5B--9B; nine models in the panel), and it is not the attention sink. Second, it is \emph{causal} in Qwen models: pushing a task-engaged state toward it makes output shorter and more generic; pushing an idle state away from it forces structured task output from an empty prompt (on Llama-3B the behavioural patch is null). Third, its relation to the public Assistant Axis is model-dependent: in Qwen3-32B the mid-to-late rest-task direction is near-orthogonal to the axis and the two interventions have graded behavioural profiles, whereas in Gemma-2-27B the overlap is concentrated in early layers (read-layer cosine 0.124) and a unified full-role-judge role battery shows no reliable Assistant-Axis role control; Llama-3.3-70B has low overlap and a flat role profile.

Our study follows a falsifiable protocol focused on existence (\S\ref{sec:k1}: linear separability, with length-matched and diverse-rest controls), delineation (\S\ref{sec:sink}--\ref{sec:wake}: not the sink; the wake curve), causal steering in Qwen models (\S\ref{sec:causal}), and the relation to the released Assistant Axis (\S\ref{sec:assistant_axis}). Circuit, gauge/knob and exploratory self-dialogue analyses are demoted to the appendix.

\medskip
\noindent\textbf{Contributions.} (1) We establish the no-task state as a measurable, linearly separable residual-stream direction across a nine-model cross-family panel, robust to template, task bank and layer controls. (2) We show it is causally load-bearing in Qwen models: bidirectional steering, residual patching and ablation flip or remove the mode and its behavioural contraction; behavioural evidence remains Qwen-scoped. (3) We compare the direction with the released Assistant Axis on Qwen3-32B, Gemma-2-27B-it and Llama-3.3-70B-Instruct: overlap is near-null at the read layer in Qwen3-32B (0.051) and Llama-3.3-70B (0.048/0.024) but early-layer concentrated in Gemma (read-layer 0.124/0.143). A unified full-role-judge battery (3 standard + 4 harder roles, $n=42$ per condition/model) shows strong Assistant-Axis control only in Qwen3-32B (standard role adherence 5.00 to 2.72 under Axis$+$, $p=1.4\times10^{-13}$), whereas Gemma (hard 3.42 to 3.17 under Axis$-$) and Llama-3.3-70B (3.00 to 2.96) are flat; geometry overlap does not predict control. A Qwen3-32B 4-bit control reproduces the low overlap (0.017/0.003), and full-precision Gemma-2-27B-it reproduces the Gemma overlap (0.203/0.246; read layer 0.127/0.154); reduced public-pipeline proxies are clearly labeled for the remaining models.

\medskip
\noindent\textbf{Relation to prior work.} Our instruments descend from representation engineering and persona-vector monitoring \cite{repe,persona}; the steering operator is the standard additive intervention, recently surveyed as an adaptation mechanism \cite{toxic}, with conceptor-based variants \cite{conceptors}. Circuit-level methods supply the intervention and ablation logic applied in the appendix \cite{meng2022rome,wang2022ioi,conmy2023acdc,elhage2021,olsson2022}; the linear-probe separability tests follow the probing literature \cite{alain2016,belinkov2022}. The closest work is the Assistant Axis \cite{assistant-axis}, which identifies the default Assistant persona direction and stabilizes behavior by activation capping; we compare our rest-task direction with its released vectors rather than treating the two as the same object. When Attention Closes \cite{attention-closes} shows that goal information can remain decodable in residual states when attention access fails; our analyses concern the no-task regime and its relation to the Assistant Axis. The state-level reading connects to massive activations and attention sinks \cite{sink,sinkemerge,bias} and to accounts of verbalizable internal concepts \cite{emotion,workspace}. To our knowledge, the no-task regime itself --- its existence, causal role, and relation to the Assistant Axis --- has not been directly measured in open instruction-tuned models.

\section{Setup}
\label{sec:setup}

\textbf{Models.} Qwen2.5-Instruct at 0.5B/3B/7B; Llama-3.2-3B-Instruct; and Qwen2.5-0.5B/3B \emph{base} (untuned) as controls. The 7B K1 runs in 4-bit (bitsandbytes NF4 under the pure-Torch backend); all other core runs use bf16. Instruct models use their native chat template; the base controls run raw text (plus a chat-template arm on 3B). Extension runs add Qwen3.5-9B-Instruct (4-bit for the original K1 panel; the circuit replication and Qwen3.5-9B circuit random control were run in bf16 on full weights) and Qwen3.5-4B-Instruct and Llama-3.2-1B-Instruct for the anti-leakage controls (Section~\ref{sec:k1}); Llama-3.2-1B-Instruct is additionally used for a small-scale behavioural and frozen-protocol replication.  The Qwen2.5-7B circuit attribution/causal, behavioural and cross-task gauge replications were also run in bf16 on full weights.

\textbf{Reading position.} For every probe we read the last-token hidden state of the context at the assistant generation position: crucially, \emph{resting and task contexts share the identical final token}, so all differences are contextual, not positional. Hidden states are read from the inner model (the lm head is bypassed).

\textbf{Prompt sets.} \emph{Rest} set: 8 minimal inputs (empty string, ``Hi.'', ``Hello.'', ``Hey.'', two Chinese greetings, ``Good morning.'', ``Hi there.''). \emph{Task} set: 20 heterogeneous prompts spanning code, math, translation, summarization, and writing. A \emph{diverse rest} set (18 items: more languages, gibberish, whitespace, punctuation, emoji) is used in the confound experiment.

\textbf{Rest-ness metric.} Per layer, anchor centroids $c_r$ (rest) and $c_t$ (task) are computed from L2-normalized states; for any state $x$, rest-ness is $\cos(x, c_r) - \cos(x, c_t)$.

\textbf{Separability.} Leave-one-out nearest-centroid accuracy (LOO) between rest and task states, reported per layer.

\textbf{Steering.} The resting direction is $\hat r_L = \mathrm{unit}(\bar h^{\mathrm{rest}}_L - \bar h^{\mathrm{task}}_L)$, extracted once per layer from held-out anchor prompts. During generation we add $\alpha \cdot s_L \cdot \hat r_{L+1}$ to the output of every layer in a mid-layer band (layers 7--21 of 28), where $s_L$ is the mean residual norm at that layer (\emph{relative} dosing). Generation samples at temperature $0.8$, top-$p$ $0.95$, 4 completions per prompt, 90 new tokens; every dose is evaluated over all 8 prompts (3 openers + 5 tasks, i.e., 32 completions per dose), generated in squads of 4 prompts with per-squad tokenization and decoding.

\textbf{Metrics.} Separability: LOO accuracy. Collapse: mean pairwise token-set Jaccard across the 4 samples of one prompt (length-sensitive; we therefore report mean length alongside every collapse figure).

\textbf{Preregistration and held-out sets.} The analysis plan
(\texttt{PREREGISTRATION.md}, shipped with the source) fixes the held-out
definitions: prompt sets (18-item diverse rest, task bank B, casual chat)
and templates (minimal, system-native) are held out; Qwen3.5-4B/9B and
Llama-3.2-1B are the held-out model set; probe layers $\{L/4,L/2,3L/4,L\}$
are fixed and the full $0\ldots L$ sweep is reported; the primary outcome is
LOO nearest-centroid accuracy; the negative controls (layer 0, raw-text
base, attention sink) are pre-specified.

\section{The no-task state exists and is distinct from the Assistant Axis in Qwen3-32B}
\label{sec:assistant_axis}
\label{sec:k1}

We give a model an empty user turn. The chat template advances to the assistant position. We read the residual stream at the final token --- \emph{before any output is generated}. This reading is the pre-response state: the model has seen the input and is about to speak.

\textbf{Headline comparison: in Qwen3-32B the no-task direction is not the Assistant Axis.} On Qwen3-32B, for which a precomputed Assistant Axis vector is publicly released \cite{assistant-axis}, we compared the rest-task direction $\hat r_L$ with the Assistant Axis at every layer (Qwen3-32B-FP8 weights, same rest/task prompt banks). In mid-to-late layers the overlap is small and well below a $0.05$ equivalence margin: the mid-layer mean $|\cos|$ is $0.027$ for 8-rest and $0.031$ for an 18-item diverse-rest direction, against a random-direction null mean of $0.011$ and 95th percentile $0.027$ (averaged over mid layers); 82\% of mid-layer cosines are below 0.05. A 1000-resample bootstrap puts the mid-layer mean signed cosine at $-0.014$ (90\% CI $[-0.032,0.007]$; equivalence TOST $p=0.001$ at margin $\pm0.05$) and mean $|\cos|$ at $0.027$ (95\% CI $[0.017,0.041]$; one-sided $p=0.001$ against $\ge0.05$); the 18-item diverse-rest direction gives mean signed $+0.005$ (90\% CI $[-0.024,0.032]$, TOST $p=0.001$) and mean $|\cos|$ $0.028$ (95\% CI $[0.013,0.050]$; $p=0.025$ against $\ge0.05$). Layer-wise cosines are $+0.05$ (layer 16), $+0.01$ (24), $+0.02$ (32), $-0.005$ (40) and $-0.05$ (48) for the 8-rest direction (bootstrap 95\% CIs in the artifact; e.g., layer 24 $[-0.016,0.019]$). At the read layer (48), cosine is $-0.051$ for 8-rest (95\% CI $[-0.062,-0.037]$) and $-0.043$ for 18-diverse-rest (95\% CI $[-0.054,-0.028]$). Early layers show small but above-null alignment (layers 0--7 reach $|\cos|$ 0.16--0.25; layer 6 is $+0.23$, CI $[0.18,0.25]$), so the claim is scoped to mid-to-late layers. The no-task direction is therefore a separate \emph{no-task/content axis}, not the Assistant-persona axis; we avoid the name ``task-engagement'' because content-bearing non-task prompts often fall on the task side of this axis.

\textbf{Different behavioural profiles: greeting versus role persona (supporting).} On the same Qwen3-32B-FP8 at the read layer (48), a matched-norm injection of the no-task direction into task prompts flips 16/18 outputs to greeting (clamp $\beta=1.5$: 12/18; baseline 0/18; random orthogonal 0/18; Assistant Axis $+$: 3/18; $-$: 0/18; exact 95\% CIs $[0.65,0.99]$, $[0.41,0.87]$, $[0.04,0.41]$, $[0.00,0.19]$), while on three role prompts (pirate/alien/angel) a blind Qwen3-14B judge's role-adherence score (1--5, $n=18$) is $5.00$ at baseline, $4.89$ under matched-norm no-task steering (a weak, ceiling-limited change, 95\% CI $[4.65,5.00]$), $5.00$ under random orthogonal steering, and $2.17$ under Assistant Axis steering toward default (95\% CI $[1.78,2.56]$; away: $4.89$). Formal condition$\times$task interaction tests (task greeting binary, role adherence scaled to [0,1], OLS with HC3) against the random control are strong for both interventions (no-task: $b=+0.911$, $t=11.2$, $p=7.0\times10^{-29}$, permutation $p<10^{-4}$; Assistant Axis: $b=+0.733$, $t=7.3$, $p=3.0\times10^{-13}$, permutation $p<10^{-4}$), but the direct no-task versus Assistant Axis condition$\times$task interaction is $b=+0.178$ (HC3 $p=0.17$; permutation $p=0.40$). The pattern is therefore a graded difference in behavioural profiles in Qwen3-32B, not a strict crossover: Assistant Axis still produces some task greeting (3/18 versus 0/18 random; much weaker than 16/18 for the no-task direction), while its role-adherence suppression (2.17 vs 5.00) is far stronger than the no-task direction's weak, ceiling-limited change (4.89 vs 5.00).

\textbf{Second released Assistant Axis model (Gemma-2-27B-it).} Using the second released Assistant Axis vector (Gemma-2-27B-it, 4-bit bnb conversion of the original checkpoint on ModelScope) with the same rest/task prompt banks gives a different relation: the mid-layer mean $|\cos|$ between the rest-task direction and the Assistant Axis is $0.201$ (8-rest) and $0.244$ (18-diverse-rest), far above the random-direction null mean $0.012$ and 95th percentile $0.029$; bootstrap 95\% CIs for mean $|\cos|$ are $[0.078,0.214]$ and $[0.079,0.232]$, and equivalence to $|\cos|<0.05$ is rejected (bootstrap $p=1.0$). The alignment is layer-varying but substantial: early layers reach $0.66$ (layer 2) and $0.63$ (layer 4), mid layers are negative at layer 12 ($-0.34$) and layer 19 ($-0.46$), and layer 32 returns $+0.21$; the signed-mid-layer TOST fails ($p=0.71$ for 8-rest, $0.58$ for 18-diverse). The relation between the no-task direction and the Assistant Axis therefore varies by model rather than being universally orthogonal: Qwen3-32B is near the random null in mid-to-late layers, whereas Gemma-2-27B-it shows substantial overlap that is concentrated in early layers. At the Gemma read layer (34), cosine is $+0.124$ for 8-rest (95\% CI $[0.059,0.197]$) and $+0.143$ for 18-diverse-rest (95\% CI $[0.075,0.205]$), far smaller than the early-layer $0.66$--$0.69$; early-layer overlap therefore should not be read as readout-layer alignment. A same-precision control loads Qwen3-32B in 4-bit from the shared bf16 checkpoint and gives mid-layer mean absolute cosine $0.017$ and read-layer (48) cosine $0.003$ against the official axis, confirming that this split is not a Qwen-FP8-versus-Gemma-4-bit quantization artifact. Reduced public-pipeline proxies (30 roles without judge) on three further models show the same early-layer alignment pattern: Gemma-3-12B-it shows strong overlap (mid-layer mean $|\cos|=0.423$), while Llama-3.1-8B gives $0.112$ (max $0.152$) and Qwen2.5-0.5B gives $0.087$ (max $0.16$). The proxy pattern is consistent with a Gemma-family early-layer/format alignment rather than a shared mid-layer no-task coordinate. On the third released-axis model, Llama-3.3-70B-Instruct (4-bit), the mid-layer mean absolute cosine is $0.052$ (8-rest) and $0.024$ (18-diverse-rest), with read layer 40 cosine $0.048$/$0.024$ and a maximum layer-69 cosine $0.115$; Llama-3.3-70B therefore belongs to the low-overlap side with Qwen3-32B, while Gemma-2-27B has mid-layer overlaps $0.201$/$0.244$. Full-precision Gemma-2-27B-it (bf16, 46 layers) gives mid-layer mean absolute cosine $0.203$/$0.246$ and read layer 34 $0.127$/$0.154$, with early layer 3 at $0.685$ and layer 19 at $-0.455$; these match the 4-bit conversion ($0.201$/$0.244$, $0.124$/$0.143$, $0.688$, $-0.459$) and exclude quantization as the source of the split. On Gemma-2-27B-it the same matched-norm behavioral profile is much weaker: task greeting is $1/6$ for the $\beta=1.5$ clamp and $2/6$ for matched linear injection (baseline $0/6$; Assistant Axis $\pm$ $0/6$; random orthogonal $0/6$), and blind Qwen3-14B role-adherence score is $5.00$ in all five conditions ($n=6$). Thus Gemma-2-27B-it shows both stronger Assistant-Axis overlap and a weaker/different behavioral profile; the clear greeting-versus-role dissociation is established only in Qwen3-32B.

Table~\ref{tab:gemma_axis} makes the moderation explicit: the overlap is concentrated in early layers (2--5), while the original Gemma role battery sits at the role-adherence ceiling (5.00) in every condition. To test whether this ceiling hid an effect, we built a unified seven-role battery (three standard roles plus four harder roles calibrated under a blind Qwen3-14B judge that sees the full role instruction and question) and ran baseline, Assistant-Axis $\pm$, no-task linear and random orthogonal steering on all three released-Axis models ($n=42$ per condition/model: 7 roles $\times$ 6 seeds; $n=24$ on the hard-role subset; Table~\ref{tab:unified}). On standard roles, Qwen3-32B shows strong Axis$+$ suppression (5.00 to 2.72, $-2.28$, $p=1.4\times10^{-13}$), while Gemma (5.00 to 4.89, $-0.11$, $p=0.33$) and Llama-3.3-70B (4.56 to 4.50, $-0.06$, $p=0.67$) are flat. On the harder roles, baseline role adherence falls to 3.33 (Qwen), 3.42 (Gemma) and 3.00 (Llama), but Assistant-Axis$-$ steering does not increase it over baseline in any model: $\Delta=-0.08$ ($p=0.75$), $-0.25$ ($p=0.19$) and $-0.04$ ($p=0.33$), respectively. Gemma Axis$-$ is above random (3.17 versus 2.58, $+0.58$, $p=0.032$), but baseline already exceeds random (3.42 versus 2.58, $p=0.0048$), so this is not role enhancement. An earlier Gemma hard-role positive control (2.58 to 3.50) used a role-id-only judge; re-judging the same calibration texts with the full-role prompt raises their baseline and removes the effect. Dose-response sweeps on one hard and one ceiling role ($n=4$ per dose) confirm the model split: Qwen3-32B standard-role adherence drops from 5.0 at baseline to 3.0 at Axis$+$ dose $+1/+2$, while Gemma and Llama-3.3 stay flat across $0.5$--$2\times$ dose. No-task steering is null on standard roles for Gemma (5.00 to 5.00) and Llama (4.56 to 4.89) and lowers Qwen standard (5.00 to 4.06, $p=0.007$) and hard roles (3.33 to 2.79, $p=0.004$). Neither geometry overlap nor hard-role headroom predicts these behavioral effects: Gemma has the highest overlap (mid 0.201, read 0.124) and no Axis control, Qwen has near-null overlap (mid 0.027, read $-0.051$) and strong Axis$+$ suppression, and Llama has low overlap (0.052, 0.048) and a flat profile; across 21 model-role units, baseline headroom does not predict Axis$-$ gain (slope 0.20, $R^2=0.12$, Spearman $\rho=0.22$, $p=0.33$; leave-one-model-out $R^2\le0.02$).

\begin{table}[ht]\centering\small
\begin{tabular}{@{}lrrrrrrrr@{}}
\toprule
model & mid $|\cos|$ & read $|\cos|$ & std base & std Axis$+$ & std Axis$-$ & hard base & hard Axis$-$ & hard rand \\
\midrule
Qwen3-32B & 0.027 & $-0.051$ & 5.00 & 2.72 & 4.44 & 3.33 & 3.25 & 3.17 \\
Gemma-2-27B-it & 0.201 & 0.124 & 5.00 & 4.89 & 4.78 & 3.42 & 3.17 & 2.58 \\
Llama-3.3-70B & 0.052 & 0.048 & 4.56 & 4.50 & 4.89 & 3.00 & 2.96 & 3.17 \\
\bottomrule
\end{tabular}
\caption{Unified role battery across the three released-Axis models (full-role blind Qwen3-14B judge, 1--5 scale). ``std'' aggregates three standard roles ($n=18$ per condition); ``hard'' aggregates four harder roles ($n=24$ per condition). Geometry is the rest-task direction overlap with the released Assistant Axis (rest8; read layer 48/34/40 for Qwen/Gemma/Llama). Axis$+$ lowers Qwen standard-role adherence strongly; harder-role Axis$-$ does not beat baseline in any model.}
\label{tab:unified}
\end{table}

\begin{figure}[t]\centering
\includegraphics[width=\linewidth]{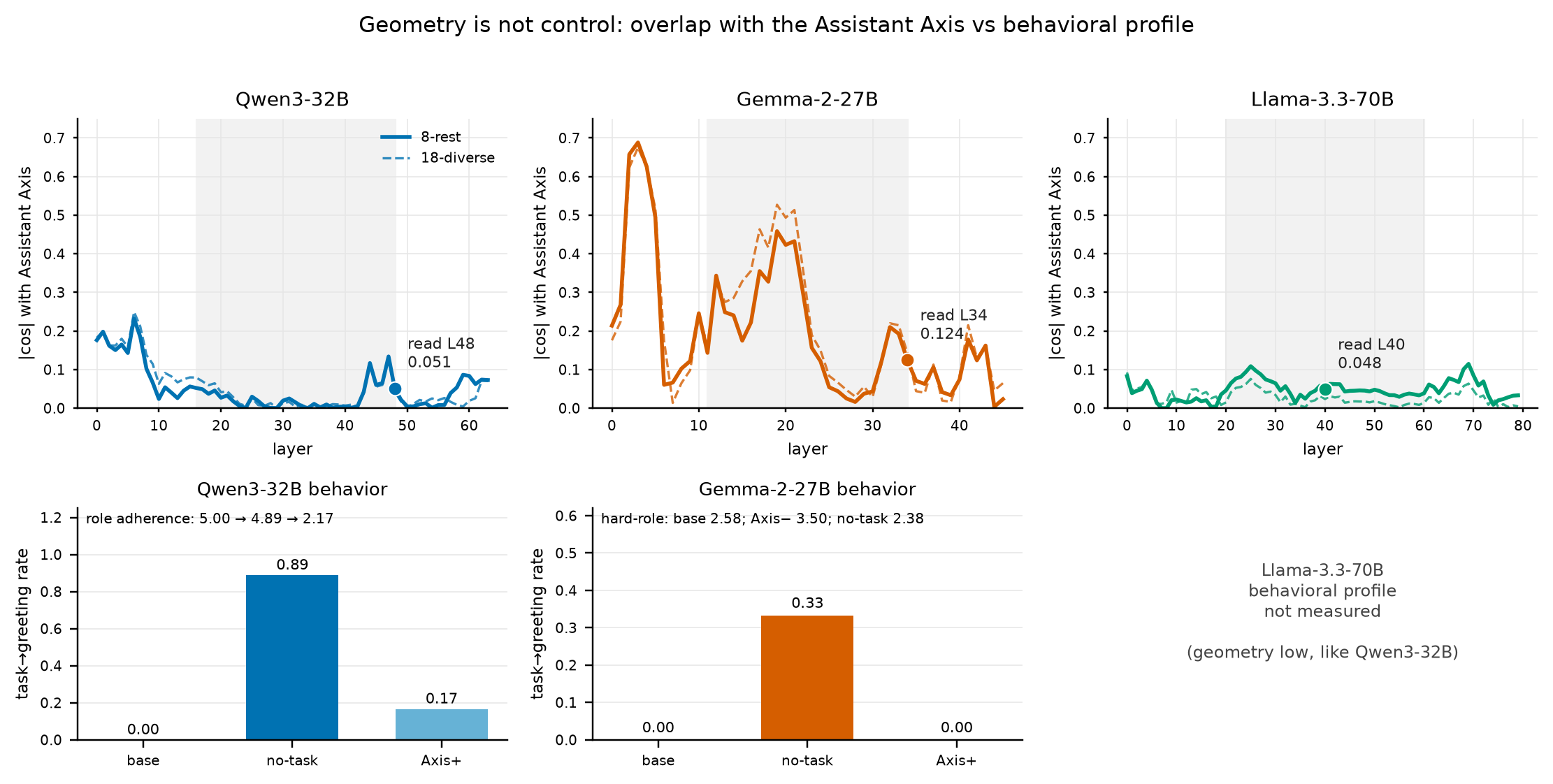}
\caption{Geometry is not control. Top: layerwise $|\cos|$ between the rest-task direction and the released Assistant Axis for Qwen3-32B (read layer 48), Gemma-2-27B-it (read layer 34) and Llama-3.3-70B-Instruct (read layer 40). Bottom: unified full-role-judge role battery (standard roles solid, harder roles hatched; baseline, Axis$+$, Axis$-$, random). Qwen3-32B shows strong Axis$+$ suppression of standard-role adherence (5.00 to 2.72); Gemma-2-27B-it and Llama-3.3-70B are flat. Geometry is not control: neither high overlap (Gemma) nor low overlap (Qwen3-32B, Llama-3.3-70B) predicts causal role control.}
\label{fig:geometry_behavior}
\end{figure}

\begin{table}[ht]\centering\small
\setlength{\tabcolsep}{3pt}
\begin{tabular}{@{}rrrrrrrrr@{}}
\toprule
\multicolumn{3}{c}{layers 0--15} & \multicolumn{3}{c}{layers 16--31} & \multicolumn{3}{c}{layers 32--45} \\
\cmidrule(lr){1-3}\cmidrule(lr){4-6}\cmidrule(lr){7-9}
layer & $\cos_8$ & $\cos_{18}$ & layer & $\cos_8$ & $\cos_{18}$ & layer & $\cos_8$ & $\cos_{18}$ \\
\midrule
0 & +0.21 & +0.18 & 16 & -0.22 & -0.36 & 32 & +0.21 & +0.22 \\
1 & +0.27 & +0.22 & 17 & -0.36 & -0.46 & 33 & +0.19 & +0.21 \\
2 & +0.66 & +0.62 & 18 & -0.33 & -0.42 & 34 & +0.12 & +0.14 \\
3 & +0.69 & +0.68 & 19 & -0.46 & -0.53 & 35 & +0.07 & +0.04 \\
4 & +0.63 & +0.62 & 20 & -0.42 & -0.49 & 36 & +0.06 & +0.04 \\
5 & +0.49 & +0.52 & 21 & -0.43 & -0.51 & 37 & +0.11 & +0.11 \\
6 & +0.06 & +0.18 & 22 & -0.30 & -0.36 & 38 & +0.04 & +0.02 \\
7 & -0.07 & -0.01 & 23 & -0.16 & -0.19 & 39 & +0.03 & +0.02 \\
8 & -0.10 & -0.06 & 24 & -0.12 & -0.15 & 40 & +0.07 & +0.08 \\
9 & -0.12 & -0.10 & 25 & -0.05 & -0.08 & 41 & +0.18 & +0.21 \\
10 & -0.25 & -0.24 & 26 & -0.04 & -0.07 & 42 & +0.12 & +0.13 \\
11 & -0.14 & -0.16 & 27 & -0.03 & -0.05 & 43 & +0.16 & +0.16 \\
12 & -0.34 & -0.33 & 28 & -0.02 & -0.03 & 44 & 0.00 & -0.05 \\
13 & -0.25 & -0.27 & 29 & -0.04 & -0.06 & 45 & +0.02 & -0.06 \\
14 & -0.24 & -0.29 & 30 & +0.04 & +0.03 &  &  &  \\
15 & -0.17 & -0.33 & 31 & +0.12 & +0.11 &  &  &  \\
\bottomrule
\end{tabular}

\vspace{4pt}
\begin{tabular}{@{}lrrrrr@{}}
\toprule
condition & baseline & no-task & Axis $+$ & Axis $-$ & random \\
\midrule
task greeting & 0/6 & 2/6 & 0/6 & 0/6 & 0/6 \\
role adherence & 5.00 & 5.00 & 5.00 & 5.00 & 4.67 \\
\bottomrule
\end{tabular}
\caption{Gemma-2-27B-it (4-bit bnb conversion): top, layerwise cosine between the rest-task direction and the released Assistant Axis for the 8-rest and 18-diverse-rest directions (all 46 layers; random-direction null mean $|\cos|=0.012$, 95th percentile 0.029; mid-layer mean $|\cos|=0.201/0.244$); bottom, behavioural ceiling ($n=6$ per cell; blind Qwen3-14B role-adherence score, 1--5). The $\beta=1.5$ clamp gives task greeting 1/6; role adherence is at its ceiling 5.00 in every condition except random orthogonal. Strong early-layer alignment is not accompanied by role-adherence headroom in this ceiling-limited battery.}
\label{tab:gemma_axis}
\end{table}

\begin{table}[ht]\centering\small
\begin{tabular}{@{}lrr@{}}
\toprule
condition (matched norm) & task greeting & role adherence \\
\midrule
baseline & 0/18 & 5.00 \\
no-task direction & 16/18 & 4.89 \\
Assistant Axis $+$ (toward default) & 3/18 & 2.17 \\
Assistant Axis $-$ (away) & 0/18 & 4.89 \\
random orthogonal & 0/18 & 5.00 \\
\bottomrule
\end{tabular}
\caption{Behavioural profile comparison on Qwen3-32B-FP8 (supporting; graded, not a strict crossover) ($n=18$ generations per cell: three task prompts $\times$ 6 seeds for greeting; three role prompts $\times$ 6 seeds for role adherence judged blindly by Qwen3-14B). No-task clamp $\beta=1.5$ gives 12/18 greeting; task greeting counts above use matched-norm linear injection. Role-adherence ceiling is 5.}
\label{tab:double_dissoc}
\end{table}

\begin{table}[ht]\centering\small
\begin{tabular}{@{}lrrrrrrrr@{}}
\toprule
layer & 0 & 8 & 16 & 24 & 32 & 40 & 48 & 63 \\
\midrule
cos rest8 & $+0.18$ & $+0.10$ & $+0.05$ & $+0.00$ & $+0.02$ & $-0.00$ & $-0.05$ & $+0.07$ \\
cos rest18 & $+0.18$ & $+0.14$ & $+0.08$ & $+0.01$ & $+0.00$ & $+0.01$ & $-0.04$ & $+0.07$ \\
\bottomrule
\end{tabular}
\caption{Cosine between the R rest-task direction and the precomputed Qwen3-32B Assistant Axis \cite{assistant-axis} by layer, for the 8-rest and 18-diverse-rest directions. Mid-layer mean $|\cos|=0.027/0.031$ vs random-direction null mean $0.011$ and 95th percentile $0.027$; early layers only show small alignment.}
\label{tab:axis}
\end{table}

\textbf{The 18-diverse-rest direction also causally flips Qwen models.} Repeating the task-to-greeting clamp with the 18-item diverse-rest direction (cosine $0.88$--$0.94$ with the 8-rest direction across models) gives, at $\beta=1.5$: Qwen2.5-0.5B $6/6$ (8-rest $6/6$), 3B $5/6$ (6/6), 7B $6/6$ (6/6), Qwen3-32B $3/6$ (4/6), and Llama-3.1-8B $0/6$ (3/6); baseline is $0/6$ throughout. The causal effect is therefore not tied to the eight greeting prompts in Qwen models, supporting a no-task/content axis rather than a greeting vector, while the diverse direction's potency is model-dependent and fails on Llama-3.1-8B. An independent non-greeting control excludes all greetings and builds the direction from 16 non-greeting null inputs (whitespace, emoji, gibberish, punctuation, numbers, short fillers; $\cos=0.75$--$0.81$ with the 8-rest direction). Clamping task prompts along this non-greeting direction at matched target projection ($1.5\times$ the 8-rest rest mean) yields greeting in Qwen2.5-0.5B $6/6$, 3B $3/6$, 7B $5/6$ and Llama-3.1-8B $0/6$ (8-rest bounds $6/6,6/6,6/6,3/6$; baseline $0/6$); at fixed $\beta=1.5$ on its own rest mean the rates are $4/6,4/6,3/6,1/6$. A direction built from non-greeting nulls therefore also causally flips task outputs in Qwen models (strong at 0.5B/7B, partial at 3B), supporting a no-task/content axis rather than a pure greeting vector, though it is weaker than the 8-rest direction and model-dependent (null on Llama).

Eight minimal null inputs --- the empty string, ``Hi.'', ``Hello.'', ``Hey.'', two Chinese greetings, ``Good morning.'', ``Hi there.'' --- all produce nearly identical pre-response states; a separate 18-item diverse-rest set (multilingual greetings, whitespace, emoji, gibberish, punctuation) is evaluated in the confound controls. Twenty diverse task prompts (code, math, translation, summarization) produce a clearly different cluster. A leave-one-out nearest-centroid classifier distinguishes the two at every mid-to-late layer in every model tested (LOO 0.96--1.0; Table~\ref{tab:k1}); layer 0 shows no separation (LOO 0.29 at the four core models).

\begin{table}[t]\centering\small
\begin{tabular}{llrrr}
\toprule
model & layers & LOO & centroid distance & spike overlap \\
\midrule
Qwen-0.5B & 6/12/18/24 & 1.0 & 0.02/0.07/0.19/0.29 & 0.26/0.20/0.22/0.10 \\
Qwen-3B   & 9/18/27/36 & 1.0/1.0/0.96/1.0 & 0.07/0.09/0.22/0.41 & 0.40/0.40/0.38/0.12 \\
Qwen-7B   & 7/14/21/28 & 1.0 & 0.06/0.09/0.27/0.36 & 0.08/0.18/0.22/0.50 \\
Llama-3B  & 7/14/21/28 & 1.0 & 0.22/0.43/0.60/0.51 & 0.48/0.58/0.44/0.12 \\
Qwen3.5-9B (4-bit) & 8/16/24/32 & 1.0 & 0.05/0.09/0.13/0.25 & 0.28/0.46/0.36/0.00 \\
\bottomrule
\end{tabular}
\caption{Existence: resting and task states are linearly separable at every mid-to-late layer (LOO 0.96--1.0). Spike overlap = fraction of the separation direction's top-50 dimensions coinciding with massive-activation dimensions. The last row is the 4-bit scale extension (8 rest vs 20 task prompts; layer 0 shows no separation).}
\label{tab:k1}
\end{table}

The separation survives length matching: truncating task contexts to the median rest-context length (31 tokens on Qwen models; 39 on Llama; left truncation is the only reduction that preserves the assistant-generation tail defining the reading position) leaves LOO at 1.0 across all models and layers --- centroid distances $0.04$--$0.61$. The resting state is a property of \emph{content-free context at the assistant position}, not of input shortness.

\textbf{Scale extension.} Qwen3.5-9B-Instruct (4-bit, bitsandbytes; 32 layers) reproduces the full K1 protocol: 8 rest vs 20 task prompts separate at every mid-to-late probe layer (LOO 1.0 at layers 8/16/24/32; centroid cosine distance 0.05/0.09/0.13/0.25), the 18-item diverse rest set also separates at LOO 1.0 at the same layers, and left-truncating task contexts to the rest median length (12 tokens) leaves LOO 1.0 at every probe layer. Mid-layer spike overlap is elevated (0.28/0.46/0.36 at layers 8/16/24) and the final layer is clean (0.00), the same profile as the four core models. This extends existence to a newer generation and to 9B. A bf16 full-weight replication of the two 4-bit tiers confirms the K1/K1b results: Qwen2.5-7B bf16 gives mid-to-late probe LOO $1.0$ and diverse-rest LOO $1.0$ (final $0.974$), and Qwen3.5-9B bf16 gives probe LOO $1.0$ at layers 8/16/24/32 and diverse-rest LOO $1.0$ at the same layers; the 4-bit rows are thus not a quantization artefact. Causal tests at these two tiers are run in bf16 (circuit replication/random controls for 9B; circuit, behavioural and cross-task gauge replications for 7B).

\textbf{Cross-family panel.} A nine-model panel (the three Qwen2.5 tiers plus six further instruct models: Qwen3 0.6B/4B/8B, Qwen3.5 0.8B/9B and Llama-3.1-8B) reproduces the mid-to-late separation (LOO 0.96--1.0 at every probe layer; diverse-rest LOO 0.97--1.0 at the final layer; Table~\ref{tab:panel}). Final-layer diverse-rest rest-ness spans 0.03--0.33 across the nine models without monotone scale ordering (Qwen3.5-9B 0.20, Llama-3.1-8B 0.33), so the $+0.14 \to +0.27 \to +0.28$ increase is specific to the three Qwen2.5 sizes and is not a general scaling law.

\begin{table}[ht]\centering\small
\begin{tabular}{@{}lrrrr@{}}
\toprule
model & layers & probe LOO (mid-late) & diverse-rest LOO & rest-ness (final) \\
\midrule
Qwen2.5-0.5B & 24 & 1.0 & 0.97 & 0.146 \\
Qwen2.5-3B   & 36 & 0.96--1.0 & 1.0 & 0.269 \\
Qwen2.5-7B   & 28 & 1.0 & 0.97 & 0.316 \\
Qwen3-0.6B   & 28 & 1.0 & 0.97 & 0.029 \\
Qwen3-4B     & 36 & 1.0 & 1.0 & 0.043 \\
Qwen3-8B     & 36 & 0.96--1.0 & 1.0 & 0.065 \\
Qwen3.5-0.8B & 24 & 0.96--1.0 & 0.97 & 0.272 \\
Qwen3.5-9B   & 32 & 1.0 & 1.0 & 0.204 \\
Llama-3.1-8B & 32 & 1.0 & 1.0 & 0.331 \\
\bottomrule
\end{tabular}
\caption{Nine-model cross-family panel (Qwen2.5 0.5B/3B/7B, Qwen3 0.6B/4B/8B, Qwen3.5 0.8B/9B, Llama-3.1-8B; K1/K1b). Probe LOO is the range over mid-to-late probe layers; diverse-rest LOO and rest-ness are at the final layer.}
\label{tab:panel}
\end{table}

\textbf{Content-bearing non-task controls.} To test the boundary further we collected 60 content-bearing non-task prompts (12 each: casual chat, opinions, emotions, stories/humor, social/roleplay) and classified them against the rest/task centroids at four probe layers on the four core models. At the final layer the task-side fraction is $0.917$ (Qwen2.5-0.5B), $0.833$ (3B), $0.967$ (7B) and $0.800$ (Llama-3.1-8B), and $0.45$--$0.97$ across mid-to-late layers; opinion and story prompts are $100\%$ task-side at every layer, whereas emotion/social prompts sometimes fall rest-side ($0.25$--$0.75$ task-side depending on model/layer). Thus the separation behaves as a content-bearing versus content-free boundary: almost any content-bearing non-task input is classified task-like, which also explains why all-layer LOO from layer 1 is so high; the task class is not ``taskhood'' but presence of content.

\textbf{Anti-leakage controls.} Three controls ask whether the separation is an artefact of the chat template, the task bank, or a shallow layer (Qwen-0.5B, Llama-3.2-1B, Qwen3.5-4B and Qwen3.5-9B). \emph{Cross-template}: re-rendering the same prompts with a minimal ``User: ... Assistant:'' template, or with a fixed system message prepended to the native template, keeps mid-to-late-layer LOO at $0.93$--$1.0$ and the centroids separated in every model (native $1.0$). \emph{Cross-task}: a second, independently written 20-prompt task bank separates from the rest inputs at LOO $1.0$ at every mid-to-late probe layer in all four models, and centroids built from the original task bank classify all 20 new-task states as task (20/20) and all rest states as rest; twelve casual, content-bearing chat prompts are not uniformly assigned to the rest side ($0$--$83\%$ task across models and layers), locating the boundary in content-free versus content-bearing context rather than in taskhood. \emph{Cross-layer}: an all-layer sweep shows the embedding layer (layer 0) carries no separation in every instruct model, while LOO is $0.96$--$1.0$ at every layer from layer 1 through the final layer (also at Qwen3.5-4B and 9B); a label-permutation null (500 shuffles) gives $p\le0.002$ at every mid-to-late probe layer of the four core models. Random prompt subsamples (5 rest and 12 task prompts per draw, 500 draws) give LOO $1.0$ in every draw for the four core models at their mid layers. The minimal template is plain text ``User: \{message\}\\n\\nAssistant:'' without chat special tokens; the length control left-truncates each task context to the rest median length (31 tokens on the Qwen2.5 models, 39 on Llama-3.2-3B, 12 on Qwen3.5-9B) while keeping the final assistant tail, so the read position and suffix token are identical for rest and task contexts. Appendix~\ref{app:leak} gives the exact templates, prompt banks, matching rules and per-model outcomes.

At the probe layers the prompt-bootstrap 95\% CIs of the centroid distances exclude zero in every case (e.g., Qwen-3B layer 18: $0.090$, CI $0.084$--$0.104$; final layer $0.407$, CI $0.360$--$0.526$; smallest CI lower bound across the four core models $0.021$ at Qwen-0.5B layer 6), the restness separation is large (Cohen's $d$ $6.8$--$11.9$) and LOO margins are positive on every prompt except one cell (Qwen-3B layer 27, minimum margin $-0.007$, the $0.96$ LOO cell; mean margins $0.02$--$0.38$). Leave-one-model-out mean centroid distance at the mid probe layer is $0.086$--$0.205$ (mean $0.172 \pm 0.172$ across the four models). Benjamini--Hochberg \cite{benjamini1995} over the family of control tests leaves $q=0.002$ (the permutation floor).

\begin{table}[ht]\centering\small
\begin{tabular}{@{}lrrrrrr@{}}
\toprule
model & native & minimal & sys-native & task B & transfer & all-layer \\
\midrule
Qwen-0.5B   & 1.0 & 0.93--1.0 & 0.96--1.0 & 1.0 & 20/20 & 0.96--1.0 \\
Llama-1B    & 1.0 & 0.96--1.0 & 1.0 & 1.0 & 20/20 & 1.0 \\
Qwen3.5-4B  & 1.0 & 1.0 & 1.0 & 1.0 & 20/20 & 1.0 \\
Qwen3.5-9B  & 1.0 & 0.96--1.0 & 1.0 & 1.0 & 20/20 & 1.0 \\
\bottomrule
\end{tabular}
\caption{Anti-leakage controls (mid-to-late probe-layer LOO). ``minimal'' and ``sys-native'' are alternative templates; ``task B'' is the new 20-prompt bank; ``transfer'' = new-task states classified as task by centroids built from the original bank; ``all-layer'' = min LOO over layers 1..$L$. Casual-chat prompts are classified task on 58--83\% (Qwen-0.5B), 25--67\% (Llama-1B), 0--25\% (Qwen3.5-4B) and 25--58\% (Qwen3.5-9B) of mid-to-late layers.}
\label{tab:leak}
\end{table}

It is also a tight manifold relative to task space. At every layer of every model, the eight resting states remain mutually closer to each other than any resting-to-task pair (within-cosine $0.89$--$0.98$ at mid layers, falling to $0.52$--$0.80$ at the final layer, while resting-to-task similarity falls faster --- e.g., $0.89 \to 0.52$ within vs.\ $0.66 \to 0.24$ across on Llama). The resting cluster tightens \emph{relative} to task space as depth grows.

\section{The no-task state is not the attention sink}
\label{sec:sink}

Sun et al.\ \cite{sink} identified extreme activations on BOS/sink tokens functioning as bias vectors \cite{bias}. The resting direction could, in principle, coincide with this subspace --- but it does not. Final-layer spike overlap is clean in three of four models ($0.10$--$0.12$), with Qwen-7B's final layer higher ($0.50$). Mid-layer overlap runs higher on two models ($0.38$--$0.58$ on Qwen-3B and Llama), meaning the separation \emph{partially} rides dimensions shared with massive activations --- but the majority of the direction lies outside the spike subspace in every model.

The base-model control sharpens the story. Base-0.5B (raw text) separates at LOO $0.92$--$0.96$ --- never 1.0 --- with embedding-layer separation already present (LOO $0.92$, centroid distance $0.49$): the raw-text distinction is partly input-statistics borne, and we flag it as such. Base-3B extends the caveat: its raw-text separation direction lies \emph{entirely} inside the sink subspace (overlap $1.00$ at layers 9--27). Under the chat-template protocol, the \emph{same base weights} separate cleanly --- LOO 1.0 at mid depth ($0.96$ at the deepest) with a substantially non-sink direction (overlap $0.20$--$0.30$). The separation exists in base models too; what instruction tuning contributes is not its creation but the \emph{relocation of the readout} --- off the input layer (chance at layer 0 in instruct vs.\ $0.875$ in base-3B raw-text) and decisively out of the sink.

\textbf{Why raw text lacks the no-task state.} Without a chat template there is no
assistant-role suffix shared by rest and task inputs, so ``the assistant
position'' is not a well-defined shared readout, and what separates
under raw text is surface statistics of the prompt. The data show
exactly that signature: separation is already present at the embedding
layer (LOO $0.92$ on base-0.5B), never reaches $1.0$ ($0.92$--$0.96$),
and the base-3B direction lies entirely inside the massive-activation
subspace (overlap $1.00$). The chat template supplies a common
assistant-generation suffix and re-organises the same weights' readout:
the direction moves off the embedding layer, out of the sink (overlap
$0.20$--$0.30$), and separates at LOO $1.0$ from layer 1 onward. The
state is thus elicited by the protocol-defined assistant position, not
by the textual input alone.

\section{Causal tests: the no-task state is load-bearing in Qwen models}
\label{sec:causal}

We compute the resting direction once from held-out anchors, then steer generation along it at seven doses. Table~\ref{tab:k2} reports the results.

\begin{table}[t]\centering\small
\begin{tabular}{lrrr}
\toprule
$\alpha$ & Qwen-3B & Qwen-7B & Llama-3B \\
\midrule
$-0.20$ & 0.12 $\pm$ 0.04 & 0.18 $\pm$ 0.07 & 0.34 $\pm$ 0.13 \\
$-0.12$ & 0.18 $\pm$ 0.10 & 0.13 $\pm$ 0.05 & 0.29 $\pm$ 0.19 \\
$-0.06$ & 0.30 $\pm$ 0.13 & 0.23 $\pm$ 0.12 & 0.36 $\pm$ 0.22 \\
$0.00$  & 0.44 $\pm$ 0.22 & 0.56 $\pm$ 0.32 & 0.59 $\pm$ 0.27 \\
$+0.06$ & 0.32 $\pm$ 0.18 & 0.33 $\pm$ 0.20 & 0.58 $\pm$ 0.36 \\
$+0.12$ & 0.31 $\pm$ 0.17 & 0.35 $\pm$ 0.05 & 0.21 $\pm$ 0.13 \\
$+0.20$ & 0.35 $\pm$ 0.29 (deg.) & 0.40 $\pm$ 0.06 & 0.31 $\pm$ 0.08 \\
\bottomrule
\end{tabular}
\caption{Dose--response, per-prompt collapse (mean $\pm$ sd over 8 prompts, 4 completions each). The unsteered baseline is the peak among coherent cells in every model; the $+0.20$ cell on Qwen-3B is degenerate (greeting-token loops, verified by hand).}
\label{tab:k2}
\end{table}

\begin{figure}[t]\centering
\includegraphics[width=0.95\linewidth]{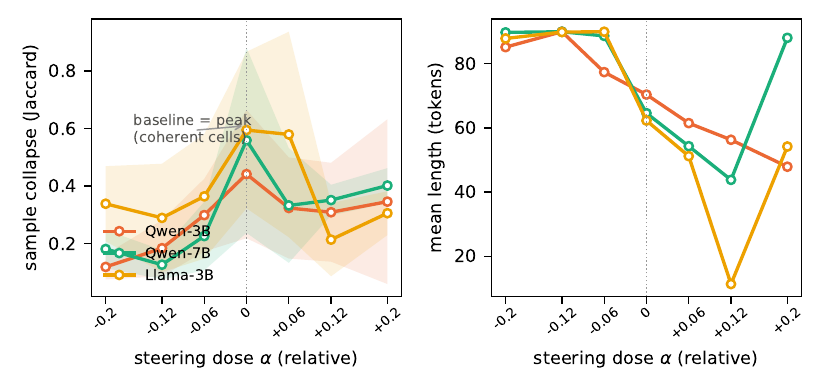}
\caption{Dose--response curves (left: collapse, mean $\pm$ sd; right: mean length). The baseline is the peak among coherent cells; negative doses lengthen into structured mode; positive doses contract through the coherent window.}
\label{fig:dose}
\end{figure}

Three findings:

\textbf{The baseline is the formulaic peak.} Unsteered responses to generic prompts are the most repetitive in every model ($0.44$, $0.56$, $0.59$ per-prompt means; sd $0.22$--$0.32$; a length-controlled recomputation from released transcripts confirms the peak on all three models). The no-task state's output --- ``Hello! How can I assist you today?'' --- is maximally predictable.

\textbf{Pushing away from rest forces work.} At negative doses, even an empty prompt produces structured output: ``To determine: 1.~**\ldots'' with code scaffolds; mean length pins at the 90-token cap. The model wakes up and starts working --- without being asked. Replicated in all four instruct models.

\textbf{Pushing toward rest contracts.} At positive doses within the coherent window, responses shorten monotonically: Qwen-3B $70 \to 62 \to 56 \to 48$ tokens; Qwen-7B $65 \to 54 \to 44$; Llama's $+0.12$ cell yields an ultra-terse mode of $\sim$11 tokens. The model becomes terser --- the behavioral signature of approaching rest. Beyond the window, output degenerates. The safe window widens with scale: Qwen-0.5B has almost none; the 7B tolerates $\pm 0.12$--$0.2$.

\section{Discussion}
\label{sec:discussion}

We discovered, measured, and (in Qwen models) found causal evidence for the no-task state: the stable internal configuration that instruction-tuned LLMs settle into when there is nothing to do. The mode appears across the scales and families tested (three Qwen sizes plus Llama), its behavioural readout is bidirectionally steerable within a measurable coherence window, and it is causally load-bearing in the Qwen models we test; its scaling over three Qwen sizes is descriptive rather than a fitted law. A direction can be geometrically close to a persona axis and still not be that mechanism; interpretability needs behavioral checks.

\textbf{Limitations.} (i) All separations are probe-level. (ii) The collapse metric is length-sensitive; we co-report mean length throughout. (iii) Mid-layer spike overlap is elevated on two models and on the 9B extension, and Qwen-7B's final layer carries substantial dimensional sharing. (iv) The base control runs in raw-text mode; the embedding-layer separation is reported as a length confound. (v) Self-dialogue probes use a 12-message window and three dialogues per model; twelve dialogues cannot exclude rare capture. (vi) The bliss lexicon is a coarse behavioral proxy. (vii) K4 is behavioral-null on Qwen-3B (its empty-prompt baseline is already greeting-mode); with the sparse top-8/top-20 coupling set the behavioural flip is clear only at 0.5B (weak at 3B/Llama-3.1-8B, floor-limited at 7B, whose baseline greeting is already 9.8 tokens), while a broader top-16/32+top-50 coupling set produces partial behavioural shifts replicating across 3B/7B/Llama-3.1-8B with task prompts unchanged; a complete flip at the rest-mean clamp ($\beta=1$) remains specific to 0.5B, with a near-complete replication at Llama-3.2-1B (0.85$\to$0.20), while at matched overshoot dose $\beta=1.5$ the task-to-greeting flip is complete (15/15) in all four core models; structural replication holds at 3B. (viii) The mechanism is local and architecture-dependent: the read site and behavioural patching are established in Qwen models (strongest at 0.5B, structural replication at 3B), the Llama-3B patch is null, and across nine models the MLP-neuron component replicates while attention-head specificity is strong in Qwen2.5/Llama/Qwen3.5-0.8B, weaker-but-specific in Qwen3.5-9B, and not specific in Qwen3 0.6B/4B/8B (where neuron ablation carries the effect), whereas held-out Qwen3-14B shows attention specificity for the gap that concentrates on massive-activation readout directions (and survives zeroing the top two outlier coordinates), but is template-fragile and behaviourally null; head identity is not unique among late-layer heads (one random eight-head set matched the top-8 shift), and the training dynamics that construct the circuit are not identified. The official Assistant Axis comparison covers two released-axis models: Qwen3-32B-FP8 (mid-layer mean $|\cos|=0.027$; equivalence TOST passes) and Gemma-2-27B-it (4-bit bnb conversion; mid-layer mean $|\cos|=0.201/0.244$; early layers up to $0.66$; equivalence rejected), the released-axis analysis covers Qwen3-32B, Gemma-2-27B-it and Llama-3.3-70B-Instruct, and reduced public-pipeline proxies are reported for Gemma-3-12B-it, Llama-3.1-8B and Qwen2.5-0.5B. Gemma-2-27B-it full-precision reproduction gives mid-layer mean absolute cosine 0.203/0.246 and read-layer (34) 0.127/0.154, matching the 4-bit estimates (0.201/0.244; 0.124/0.143), and a same-precision Qwen3-32B 4-bit control gives low overlap (0.017/0.003); quantization therefore does not explain either side of the split. Llama-3.3-70B is evaluated in 4-bit (mid 0.052/0.024; read layer 40 0.048/0.024). The behavioural profile comparison covers Qwen3-32B ($n=18$ per condition in the original three-role battery, clear dissociation), Gemma-2-27B-it ($n=6$ per cell originally, ceiling-limited, weak task steering) and Llama-3.3-70B-Instruct ($n=42$ per condition in the unified battery); the clear greeting-versus-role dissociation is established only in Qwen3-32B. On the unified full-role-judge battery, Qwen3-32B shows strong Axis$+$ suppression of standard-role adherence (5.00 to 2.72, $p=1.4\times10^{-13}$), while Gemma (standard 5.00 to 4.89; hard 3.42 to 3.17) and Llama-3.3-70B (standard 4.56 to 4.50; hard 3.00 to 2.96) are flat; the earlier Gemma hard-role positive control from a role-id-only judge (2.58 to 3.50) did not replicate under full-role judging. A same-precision Qwen3-32B 4-bit control reproduces the low overlap (mid-layer mean absolute cosine $0.017$; read layer $0.003$), so quantization is not driving the split; the released-axis analysis covers Qwen3-32B, Gemma-2-27B-it (validated in full precision against its 4-bit conversion) and the 4-bit Llama-3.3-70B-Instruct checkpoint. (ix) Scale points are broadened to a nine-model cross-family panel (Qwen2.5 0.5B/3B/7B, Qwen3 0.6B/4B/8B, Qwen3.5 0.8B/9B, Llama-3.1-8B) and the circuit is tested across all nine (MLP-neuron component reduces the gap in all; head/component specificity varies by family); no systematic multi-family, multi-scale ladder was run. (x) The gauge is validated within one task family and prompt set (leave-one-opener-out $r=0.87/0.98$) plus one held-out cross-task opener/topic validation on Qwen2.5-0.5B/3B/7B and Llama-3.1-8B (ranging from $r=-0.986$ at 0.5B to $-0.469$ at 7B), with failure cases reported; the deployment conclusion is model-dependent and weakest at 7B. (xi) All exploratory circuit analyses (attribution, ablation, random controls, dose-response, behavioural readout and cross-template checks) were post-hoc, not pre-registered; the protocol was frozen in \texttt{CIRCUIT\_PREREGISTRATION.md} and the Qwen3-14B and Gemma-3-12B runs after freezing are held-out confirmations of that protocol, not tests of the exploratory claims.

\section*{Reproducibility}
All experiments run from scripts in an \texttt{experiments/} directory (existence, wake, steering, self-dialogue, mechanism, gauge, knob, plus a no-mmap safetensors loader developed for Windows commit-limit environments). Every table is generated from a \texttt{summary.json} in the \texttt{results/} tree. Per-sample transcripts for all generation experiments are included. Anchor prompts, task prompts, the diverse rest set, the bliss lexicon, and all dose grids are embedded verbatim in the scripts. Scripts, results, and transcripts will be released.

\appendix

\section{Supporting: Where the direction is read (circuit and path patching)}
\label{sec:k4}

On Qwen2.5-0.5B, we swap the resting component into a task context at each layer and read the behavioral effect. At layers 6 and 12: nothing changes --- task outputs stay structured. At layer 18: all three task prompts flip to greeting mode (``Hello! How can I help you with writing\ldots''). The direction is read in the late-middle block. (The patch is scored by generation behavior, not by the rest-ness projection: the projection at the patch site itself barely moves, because the behavioral readout sits downstream of the patch, where the swapped component is consumed.)

Ablating the component (zeroing it at mid-band layers) degrades separability from LOO 1.0 to $0.86$--$0.93$ --- downstream layers partially re-encode from raw content --- and removes the positive-steering contraction: responses that shorten to $\sim$19 tokens under steering toward rest rebound to $\sim$48 with the component ablated. The direction is sufficient to install greeting mode and necessary for the full contraction, though not the sole carrier.

Decoding the direction at layer 18 boosts the welcome family (\emph{welcome}, \emph{greetings}) and, at the final layer, promotes \emph{Hello}, \emph{Hi}, \emph{Good} over task-continuation tokens. The resting direction is a nameable assistant-greeting-mode feature.

On Qwen2.5-3B, the read site replicates at matched relative depth (layer 27 of 36, the same 0.75 fraction), with 2/3 task prompts flipping to greeting mode (patches at layers 9 and 18 do not flip); full ablation degrades final-layer separability (LOO $1.0 \to 0.82$); the decode boosts the multilingual greeting family (\emph{Hello}, \emph{Ni hao}, \emph{Bonjour}, \emph{Hola}); the behavioral ablation test is uninformative here (the 3B empty-prompt baseline is already greeting-mode, consistent with its weak positive window). On Llama-3.2-3B, the patch does not flip behavior (all patched generations remain structured or other) and the behavioral ablation is null --- though the decode still boosts the greeting family. The behavioral mechanism is Qwen-scoped, while the direction's geometric existence and decoding are cross-family.

\textbf{Multi-task, multi-model dose--response.} To test whether the
behavioural patch generalises beyond a greedy single run, we ran a
sampled dose--response study: three tasks (linked-list code, the
$\sqrt{2}$ proof, WWI summary) $\times$ five sampling seeds $\times$ four
patch strengths $\beta\in\{0,0.25,0.5,1\}$ at the read layer ($3L/4$),
classifying generations as greeting / structured / other. Greeting rates
at $\beta = 0/0.25/0.5/1$: Qwen2.5-0.5B $0/0/26.7/86.7\%$; Qwen2.5-3B
$0/0/0/60.0\%$; Qwen2.5-7B $0/0/0/53.3\%$; Llama-3.1-8B
$0/0/0/6.7\%$ (1/15). The patch installs greeting behavior dose-dependently
in all three Qwen models and is near-null on a third-family Llama model
(Llama-3.1-8B), which we treat as the boundary of the causal claim.

\textbf{Multi-task ablation.} We attempted to replicate the behavioural ablation (removing the resting component along the mid-band, with and without $+0.12$ unit-direction steering) on three tasks $\times$ five sampling seeds $\times$ four models (Qwen2.5-0.5B/3B/7B, Llama-3.1-8B; 128-token cap). At this dose the positive-steering contraction of the empty-prompt A2 test did not appear on any of the three task prompts (base/steer/steer+ablate mean lengths $\approx123$--$128$ tokens on all four models); ablation shortened responses only mildly on 0.5B ($117.5$), 3B ($110.7$) and Llama-3.1-8B ($99.1$) and changed the label mix modestly (structured rate $0.87\to0.60$ on 0.5B). \textbf{Why this arm is null: absolute vs relative dose.} The $+0.12$ steering is an absolute offset along a unit direction, whereas the K2/K3 steering protocol used relative doses $\alpha$ times each layer's mean residual norm (and the $\beta$ patch sets the full rest--task projection gap $\kappa$). At the mid-band the mean residual norm is $9.7$--$28.2$ (0.5B), $38.3$--$97.0$ (3B), $32.4$--$122.2$ (7B) and $5.1$--$19.1$ (Llama-3.1-8B), and $\kappa=17.0/60.3/83.9/16.4$ at the readpoint; $+0.12$ is $0.1$--$2.3\%$ of the per-layer residual norm ($0.10$--$0.63\%$ at the readpoint) and $0.14$--$0.73\%$ of $\kappa$. Re-running the relative-dose sweep on the same three task prompts restores the contraction: at $\alpha=0.1$, aggregated over the three prompts (five seeds per cell), Qwen2.5-0.5B/3B/7B and Llama-3.1-8B drop from $122.7/128.0/128.0/128.0$ to $42.3/25.9/52.5/20.9$ tokens, greeting rate rises from $0.07/0.00/0.00/0.00$ to $1.00/1.00/0.93/0.93$, and structured rate falls from $0.93/0.67/0.47/0.40$ to $0.00/0.00/0.07/0.00$; $\alpha=0.05$ is intermediate and $\alpha=0.2$--$0.4$ degenerates into long greeting loops. Absolute $+0.12$ is indistinguishable from baseline (mean lengths $120.3/128.0/128.0/128.1$, greeting $0.07/0.00/0.00/0.00$). The cross-task ablation null is therefore a dose-unit artifact, not evidence that task content blocks the resting direction; fixed absolute steering strengths are not comparable across layers or models.

\paragraph{Circuit-attribution method.} All mechanism numbers use the same final assistant-position token and read layer $3L/4$ as K1. Let $r$ be the unit mean rest--task direction at that layer. For each prompt the residual stream before the read layer is $h_0+\sum_{l<3L/4}(a_l+m_l)$ with attention and MLP outputs $a_l,m_l$; projecting onto $r$ makes the sublayer contributions additive (reconstruction error $0.03$ in 0.5B). Within $a_l$, a head's contribution is the $o\_proj$ weight slice applied to that head's input block; within $m_l$, a neuron's contribution is its activated intermediate value times the projection onto $r$ of the corresponding $down\_proj$ column. Candidate writers are the top eight heads and top twenty neurons by rest-minus-task difference; for Qwen3.5 hybrid layers the same decomposition uses the GatedDeltaNet output-projection value-head blocks in place of self-attention heads. Causal ablations zero the corresponding $o\_proj$ input slice (heads) or $down\_proj$ input column (neurons) at all positions; random controls sample the same number of heads/neurons uniformly from the same model excluding the candidates. Reported random-control intervals use 20 random draws; behavioural replication uses 5 sampling seeds per prompt, two null inputs, two Task-A prompts and one Task-B prompt from Appendix~\ref{app:leak} (the task-B behavioural classifier is not informative; cross-task evidence is the readout test above).

\textbf{Attention-head/MLP-neuron circuit.} We decompose the resting-mode readout at the final assistant-position token into per-sublayer, per-head and per-neuron contributions along $r$. In Qwen2.5-0.5B the sublayer sum reconstructs the readout to $0.03$ (rest $13.69$ vs sum $13.69$; task $-3.11$ vs $-3.14$). Over blocks $0..3L/4-1$ the rest--task gap ($17.0$) is written mostly by late MLP layers ($12.95$) and late attention layers ($3.85$); the largest writers are MLP layers 16 ($+3.87$) and 17 ($+3.80$), attention layers 14 ($+1.11$), 17 ($+0.59$) and 15 ($+0.44$), with top attention heads (14,7), (14,9), (14,13), (9,2), (10,12), (14,11), (17,8), (15,9) and top neurons (16,4301), (13,1633), (15,3706), (16,1442), (15,516). The same late motif appears in 3B at layer 26 ($=3L/4-1$): MLP layer 26 contributes $+18.25$ of gap $60.5$ and attention layer 26 $+5.82$, with top heads (26,8), (26,12), (24,5), (23,12), (26,13), (24,0), (22,0), (21,11). Qwen2.5-7B repeats it at layers 18--20 (gap $86.7$: attention $18.46$, MLP $68.28$; MLP layer 20 $+25.18$, layer 19 $+13.17$, attention layer 19 $+4.50$; top positive heads (19,2), (20,1), (19,19), (19,24), (18,15), (18,20), (19,14), (20,10); top neuron (20,11421). Llama-3.1-8B shows the MLP-dominated part (layers 22--23; gap $16.4$) with weaker attention heads (top (22,6), (21,10), (17,31), (16,3), (17,21), (14,31), (15,5), (16,4)). A separate suffix-attention screen (layers 12--15, Table~\ref{tab:leak}) identifies a correlation-only set: zeroing those top-8 suffix heads leaves K1 LOO at $1.0$ and the minimal template still separates, so they are not the circuit found here.

\textbf{Causal test.} Zeroing the eight top heads (o\_proj slices) lowers rest-prompt restness from $13.67$ to $3.27$ in 0.5B (gap $16.8\to6.96$, $-59\%$) and from $31.53$ to $10.74$ in 3B (gap $60.5\to38.8$, $-36\%$), while task restness changes by at most $0.97$. The top-$k$ dose-response is monotone in 0.5B: restness changes $-2.87$ ($k=1$), $-5.84$ ($k=2$), $-7.75$ ($k=4$), $-10.40$ ($k=8$), with task restness changing by at most $0.54$; matched random-$k$ sets change restness by $-0.03\pm0.46$, $-0.06\pm0.63$, $-0.45\pm0.26$ and $-4.09\pm5.73$ (range $-12.6$ to $+0.11$ at $k=8$, reflecting redundancy among late-layer heads). Twenty random eight-head sets move rest restness by mean $-1.41$ (SD $3.39$, range $-11.1$ to $+2.10$); the top-8 shift $-10.40$ is $2.66$ SD below the random mean (empirical $p=0.14$ with one random set reaching $-11.1$), so the effect is concentrated in late layers but head identity is not unique. Cross-template: the same top-8-head/top-20-neuron/both ablations reduce the rest--task gap under a minimal ``User: ... Assistant:'' template from $16.10$ to $6.22/9.71/4.83$ and under a system-native template from $18.38$ to $8.39/9.82/4.78$. Zeroing the top-20 MLP neurons lowers rest restness from $13.67$ to $4.51$ (0.5B; 20 random-20 sets $-0.12\pm0.18$, range $-0.59$ to $+0.15$; shift $-9.16$, $z=-51.7$, empirical $p=0.048$ at the 1/21 floor) and from $31.53$ to $13.36$ (3B; single random-20 control $-0.17$); combined head+neuron ablation gives rest $-0.33$ (gap $4.03$, $-76\%$). Qwen2.5-7B replicates in the same direction: baseline rest restness $62.55$ (gap $86.7$) drops to $45.33$ under top-8 head ablation (gap $68.9$, $-20\%$) and to $48.34$ under top-20 neurons (gap $73.3$, $-16\%$), while random-8 heads and random-20 neurons move it to $64.18$ and $62.64$. In 3B, top-20 neurons lower rest restness by $18.17$ and random controls move it by $-1.27$/$-0.17$; in 7B the rest--task gap remains large after the partial ablation because MLP layers beyond the read layer re-encode part of it. Ablating the top heads cuts the top-20 neurons' rest contribution from $5.64$ to $2.23$ in 0.5B (random-head control $5.46$), placing the attention heads upstream of the MLP neurons. On Llama-3.1-8B the same ablations lower restness by $1.45$ (top-8 heads) and $1.82$ (top-20 neurons) of gap $16.4$ (random controls $\le0.07$), a weaker but present circuit. Cross-task: on the 20-prompt task bank B the same ablation reduces the rest--task gap from $16.33$ to $6.93$ (top-8 heads), $8.22$ (top-20 neurons) and $3.99$ (both), with task-B restness $-2.66\to-3.66/-3.71/-4.32$; the task prompt therefore stays task-like after the dose correction. Behaviourally, on the empty prompt in 0.5B baseline produces greeting 5/5 (mean 39 tokens); ablating the top-8 heads drops greeting to 2/5 (mean 68) and combined head+neuron ablation to 1/5 with 4/5 structured replies (mean 124), whereas random head/neuron ablations leave greeting 5/5 (24/39.8 tokens); the task prompt stays structured 5/5 and 128 tokens in every condition. Across two null inputs (empty, ``Hi.'') $\times$ five sampling seeds, the rest greeting rate falls from $1.0$ to $0.6$ (top-8 heads) and $0.4$ (combined; mean lengths $34\to74/106$; random-8 $1.0$/$43.5$ tokens), while two Task-A prompts are unchanged (greeting $0.1$, structured $0.9$, mean length $124\to125/128$). \textbf{Multi-model behavioural test.} With 3 null inputs and 3 Task-A prompts (4 sampling seeds per prompt), joint head+neuron ablation in 0.5B reduces the rest greeting rate from $1.0$ to $0.42$ and lengthens responses from $31$ to $113$ tokens (random-both $0.92$/$26$), while Task prompts stay greeting $0$ with structured rate $0.92\to1.0$ and length $128$. The behavioural effect is much weaker outside 0.5B: 3B rest greeting $1.0\to0.92$ (random-both $1.0$; Task structured $0.67\to0.58$), Llama-3.1-8B $1.0\to0.75$ (random-both $0.83$; Task structured $0.50\to0.42$), and 7B baseline is already a terse greeting (mean $9.8$ tokens) with joint ablation leaving greeting $1.0$ (length $15.2$; random-both $1.0$/$8.7$; Task structured $0.67$ unchanged). Task prompts are unchanged in every model. Broader coupling-set ablation
(top-16/32 heads + top-50 neurons, matched random-big controls) changes
the picture: at top-32/50 rest greeting falls $1.0\to0.67$ with
structured $0\to0.33$ in 3B (restness $-0.5\to-16.0$ vs random-big
$1.0$/$-2.2$), $1.0\to0.67$ with structured $0\to0.17$ and length
$10.7\to48.7$ in 7B (restness $27.9\to-4.1$ vs random-big $1.0$/$19.6$),
and at top-16/50 $1.0\to0.33$ with length $15.5\to27.7$ in Llama-3.1-8B
(restness $2.25\to-1.18$ vs random-big $1.0$/$2.28$), while Task prompts
remain unchanged. Thus the earlier weak 3B/Llama and floor-limited 7B
behaviour reflects an under-sized coupling set; partial behavioural
shifts replicate across models with broader ablation, while a complete
flip at the rest-mean clamp ($\beta=1$) remains specific to 0.5B among the tested checkpoints; at matched overshoot dose $\beta=1.5$ it is complete (15/15) in all six tested models (next paragraph). At Llama-3.2-1B-Instruct (not used for circuit discovery; 10 seeds, $n=20$ rest generations per condition), joint ablation lowers rest greeting from $0.85$ to $0.20$ (heads-only $0.25$, neurons-only $0.65$, random-big $0.80$; Fisher exact vs.\ baseline $p=3.3\times10^{-4}$ for heads and $8.8\times10^{-5}$ for joint, $p=0.27$ for neurons and $p=1.0$ for random-big) with task greeting $0.0$ and task structure $0.50\to0.65$ (task labels essentially unchanged), a near-complete small-scale flip placing the behavioural transition at small scale rather than one checkpoint. Decomposing the top-32/50 behavioural
effect into components (3 seeds, same prompts): in 0.5B heads-only
already flips rest greeting $1.0\to0.0$ (structured $0.67$, length
$36\to96$) while neurons-only leaves greeting $1.0$ (length $37$), joint
gives greeting $0.0$/structured $1.0$, and random-big leaves greeting
$1.0$; in 3B and 7B heads-only and neurons-only alone leave rest
greeting $1.0$ (joint drops it to $0.67$), and in Llama-3.1-8B
heads-only gives $0.83$, neurons-only $0.50$, joint $0.33$ while
random-big stays $1.0$. Task prompts remain unchanged except minor label
shifts (structured $0.83$--$1.0$). The joint circuit is therefore the
behavioural unit; attention-only suffices at 0.5B, neuron-only does not
flip rest behaviour, and matched random-big is null. Table~\ref{tab:beh_decomp} summarizes the behavioural decomposition. Behavioral dose-response over top-2/4/8
heads plus top-20 neurons (3 seeds, 2 null + 2 Task-A prompts, 96-token
cap) is likewise weak outside 0.5B: Llama-3.1-8B rest response length
rises $15.5\to26.5\to28.3\to36.3$ and greeting falls $1.0\to0.67$ only
at dose 8 (random-both $0.83$/$14.8$), 3B rest greeting falls only at
dose 8 ($1.0\to0.83$, length $35.5\to24.3$; random-both $1.0$/$30.8$),
and 7B stays greeting $1.0$ (length $10.7\to14.8$; random-both
$1.0$/16.0), with Task prompts unchanged throughout. Under the minimal
template, joint ablation lowers rest greeting on 3B ($0.50\to0.17$;
structured $0.17\to0.83$) and Llama ($0.83\to0.50$) but raises it on 7B
($0.50\to0.67$); cross-template behavioural effects are template- and
model-dependent.

\begin{table}[ht]\centering\small
\begin{tabular}{@{}lccccc@{}}
\toprule
model & base & heads-only & neurons-only & joint & random-big \\
\midrule
Qwen2.5-0.5B rest greet & 1.00 & 0.00 & 1.00 & 0.00 & 1.00 \\
Qwen2.5-3B rest greet & 1.00 & 1.00 & 1.00 & 0.67 & 1.00 \\
Qwen2.5-7B rest greet & 1.00 & 1.00 & 1.00 & 0.67 & 1.00 \\
Llama-3.1-8B rest greet & 1.00 & 0.83 & 0.50 & 0.33 & 1.00 \\
Llama-3.2-1B rest greet & 0.85 & 0.25 & 0.65 & 0.20 & 0.80 \\
\bottomrule
\end{tabular}
\caption{Behavioural decomposition (top-32 heads / top-50 neurons, 3
seeds except Llama-3.2-1B 10 seeds): rest-input greeting rate under baseline, heads-only,
neurons-only, joint and matched random-big ablation. Task prompts
remain unchanged relative to baseline (task greeting 0.0; structured 0.50--1.0 depending on model).}
\label{tab:beh_decomp}
\end{table}

\textbf{Protocol path patching and the read layer.} On Qwen2.5-0.5B we patched residual states from rest prompts into task prompts at the final 5-token assistant suffix and, as a sink control, at token 0. Patching the assistant suffix at layers 6/10/12/14/15/16/17 raises task restness (baseline $-3.14$) by $+3.06/+3.02/+2.78/+5.18/+3.57/+3.70/+1.86$, whereas patching token 0 at the same layers changes it by $\le0.16$ for layers $\ge14$ ($+2.63/+1.15$ only at layers 6/10); the readout path therefore runs through the assistant-suffix residual state, not through the token-0 sink state. Patching the mean rest-minus-task output of the top-8 circuit heads at the final token adds $+6.70$ and replacing top-20 neuron activations with their rest means adds $+6.59$; both sit on the same suffix$\to$head$\to$neuron$\to$readout path. The read point layer $3L/4$ is where this late path is complete: MLP layers 13--17 contribute 12.95 of the 17.0 gap and attention layers 9--17 3.85, and in the K4 layer sweep patching the resting residual flips all three task prompts to greeting at layer 18 but at neither layer 6 nor 12 (3B: flips at layer 27 $=3L/4$ but not at 9/18); downstream layers decode the state to greeting logits, while the read layer $3L/4$ is the earliest relative depth at which writing the residual is behaviourally sufficient. The protocol transfers without re-selection to Qwen2.5-3B, Qwen2.5-7B and Llama-3.1-8B: suffix patching at late layers raises task restness far above the token-0 control (3B baseline $-28.99$: suffix at layers 9/13/18/22/23/25/26 $+44.25/+30.05/+32.12/+31.66/+29.31/+24.29/+18.43$ vs.\ token-0 $+24.37/+16.63/+8.89/+5.97/+4.75/+3.08/+0.35$; 7B baseline $-24.18$: suffix at layers 10/14/17/19/20 $+24.18/+33.53/+37.94/+36.05/+20.20$ vs.\ token-0 within $\pm0.08$; Llama baseline $-8.21$: suffix at layers 12/16/20/22/23 $+7.45/+7.24/+7.71/+11.54/+9.94$ vs.\ token-0 $\le0.46$), and patching top-8 head outputs or top-20 neuron activations adds $+15.61/+14.66$ (3B), $+15.22/+15.81$ (7B) and $+2.04/+2.78$ (Llama), confirming the same suffix$\to$head$\to$neuron$\to$readout path beyond 0.5B. The same protocol on Llama-3.2-1B (baseline $-3.52$) gives suffix patches at layers 4/8/10/11 of $+3.36/+4.54/+4.00/+4.15$ against token-0 $+0.24/+0.30/+0.25/+0.21$, with head $+1.99$ and neuron $+1.60$ patches, replicating the path at 1B scale. 

\textbf{Behavioural flip at matched overshoot dose across scale.} The complete-flip criterion was previously met only at 0.5B because the residual patch was clamped at the rest mean ($\beta=1$). Sweeping $\beta\in\{1,1.5,2,3\}$ at the read layer on three task prompts (5 seeds each, $n=15$ per condition) shows that $\beta=1.5$ flips all six tested instruction-tuned models completely to greeting (Qwen2.5-0.5B/3B/7B, Llama-3.1-8B, Qwen3-8B and Qwen3.5-9B; the last two with thinking disabled, since their default templates open a reasoning block before output; 15/15 each). At $\beta=1.0$ the flip is partial outside 0.5B ($0.87/0.60/0.53/0.07$ for the four core models and $0.67/0.60$ for Qwen3-8B/Qwen3.5-9B; baseline $0.0$), while $\beta=2$ and full rest-state replacement give $1.0$ in all six (3B at $\beta=3$ is $0.87$). Overshooting the rest projection is therefore sufficient for a complete behavioural flip in every tested model; the apparent 0.5B-specificity was a dose-scale artefact of clamping at the rest mean.

\begin{table}[ht]\centering\small
\begin{tabular}{@{}lrrrrrr@{}}
\toprule
model & $\beta{=}0$ & $\beta{=}1$ & $\beta{=}1.5$ & $\beta{=}2$ & $\beta{=}3$ & replace \\
\midrule
Qwen2.5-0.5B & 0.00 & 0.87 & 1.00 & 1.00 & 1.00 & 1.00 \\
Qwen2.5-3B & 0.00 & 0.60 & 1.00 & 1.00 & 0.87 & 1.00 \\
Qwen2.5-7B & 0.00 & 0.53 & 1.00 & 1.00 & 1.00 & 1.00 \\
Llama-3.1-8B & 0.00 & 0.07 & 1.00 & 1.00 & 1.00 & 1.00 \\
Qwen3-8B (no-think) & 0.00 & 0.67 & 1.00 & 1.00 & 1.00 & 1.00 \\
Qwen3.5-9B (no-think) & 0.00 & 0.60 & 1.00 & 1.00 & 1.00 & 1.00 \\
\bottomrule
\end{tabular}
\caption{Task-to-greeting flip rate (3 tasks $\times$ 5 seeds, $n=15$) under read-layer resting-projection clamping at dose $\beta$ (fraction of the rest mean; $\beta=1$ clamps to the rest mean) and full rest-state replacement (`replace'). Qwen3-8B and Qwen3.5-9B run with thinking disabled.}
\label{tab:flip_dose}
\end{table}

\textbf{Post-hoc status and fixed protocol.} The circuit analyses were exploratory and post-hoc, not pre-registered; the fixed selection, random-matching, dose-response, behavioural-readout and cross-template rules for future confirmation are recorded in \texttt{CIRCUIT\_PREREGISTRATION.md} (shipped with the source).

\textbf{Held-out confirmation (Qwen3-14B).} We then ran the frozen protocol unchanged on Qwen3-14B, a model never used in the exploratory analysis. Selection picks 8 positive attention components and 20 neurons below read layer $3L/4=30$. Baseline rest-task gap is large ($1023.8$) because the read layer carries a massive-activation outlier (residual norm $\approx9.5\times10^3$, max coordinate $\approx9.4\times10^3$). Ablating the top-8 components reduces the gap to $6.1$ (random-8 components: $955.9\pm64.8$) and top-20 neurons to $390.6$ (random-20: $979.0\pm30.7$); on 20 held-out Task-B prompts the gap drops from $1183.0$ to $2.3$ (components) and $842.4$ (neurons). Thus attention specificity is family- and scale-local rather than uniformly absent in Qwen3: null at 0.6B/4B/8B, specific at held-out 14B. Three caveats keep this from overturning the Qwen3 negative: the selection does not transfer to the minimal template (baseline gap $274.2$, top components $267.3$, joint $271.2$), the readout is dominated by massive-activation coordinates (two leading read-layer dimensions, 731 and 2994, carry rest/task means $9632/10637$ and $1446/1628$; a control that zeroes the top-1/top-2 outlier dimensions lowers the baseline gap from $1023.8$ to $196.1/72.0$, yet top-8 components still cut it to $11.0/18.3$ versus $80.0/48.2$ for top-20 neurons, so attention specificity is not an artifact of one scalar coordinate and instead targets the dominant readout directions), and the behavioural readout is null (rest greeting baseline $0.90$, heads-only $1.00$, neurons-only $1.00$, joint $1.00$, random-big $0.90$; task greeting $0.0$ throughout). The held-out run therefore confirms the protocol's gap criterion while showing that a gap-specific attention circuit need not be behaviourally load-bearing.

\textbf{Second held-out model (Gemma-3-12B-it).} The same frozen protocol applied to a cross-family held-out model, Gemma-3-12B-it (read layer $3L/4=36$), gives baseline gap $15666.1$; top-8 attention components reduce it to $14818.5$ (random-8: $15512.3\pm90.3$, only $5.4\%$), top-20 neurons to $12482.2$ (random-20: $15642.4\pm12.5$, $20.3\%$) and joint to $11905.4$. The same ordering holds on held-out Task-B prompts ($15537.0\to14665.3/12297.9/11811.9$) and on all three templates (minimal $15867.0\to15021.3/11909.0/11388.1$; sys-native $15833.7\to14977.3/13175.5/12351.5$). Behaviour is essentially null: rest greeting baseline $1.00$, heads-only $1.00$, neurons-only $0.90$, joint $0.90$, random-big/heads/neurons $1.00$, task greeting $0.0$ and task structure $0.50$ unchanged throughout. The MLP-neuron component thus replicates in a second held-out family while attention specificity is weak. The frozen protocol also transfers to Llama-3.2-1B-Instruct (not used for circuit discovery): baseline gap $7.31$ falls to $4.51$ under top-8 components (random-8 $6.87\pm0.26$), $4.96$ under top-20 neurons (random-20 $7.29\pm0.01$) and $3.40$ under the joint ablation, with the same ordering on Task-B ($7.34\to4.56/5.00/3.43$) and on minimal ($6.29\to4.12/3.41/2.41$) and system-native ($7.29\to4.36/4.80/3.20$) templates. A cross-domain held-out model, Qwen2.5-Coder-7B-Instruct, also satisfies the protocol: baseline gap $124.3$ falls to $104.4$ under top-8 components (random-8 $124.2\pm1.5$), $110.6$ under top-20 neurons (random-20 $124.2\pm0.3$) and $93.9$ under the joint ablation; Task-B $125.9\to106.2/111.8/95.4$; minimal $123.3\to105.4/112.6/97.4$ and system-native $130.5\to111.0/117.5/101.0$; behaviour is essentially null (rest greeting $1.0\to0.9$ joint, random-big $1.0$, task unchanged).

\begin{table}[ht]\centering\small
\begin{tabular}{@{}lrrrrrrr@{}}
\toprule
model & base & top-8 comp. & rand-8 & top-20 neu. & rand-20 & joint & Task-B joint \\
\midrule
Qwen3-14B & 1023.8 & 6.1 & $955.9\pm64.8$ & 390.6 & $979.0\pm30.7$ & 13.5 & 10.9 \\
Gemma-3-12B & 15666.1 & 14818.5 & $15512.3\pm90.3$ & 12482.2 & $15642.4\pm12.5$ & 11905.4 & 11811.9 \\
Qwen2.5-Coder-7B & 124.3 & 104.4 & $124.2\pm1.5$ & 110.6 & $124.2\pm0.3$ & 93.9 & 95.4 \\
\bottomrule
\end{tabular}
\caption{Held-out confirmations under the frozen circuit protocol (rest--task gap at the read layer). Qwen3-14B Task-B baseline $1183.0$; Gemma Task-B baseline $15537.0$. Behavioural rest greeting: Qwen3-14B $0.90\to1.00$ (joint), random-big $0.90$; Gemma $1.00\to0.90$, random-big $1.00$; task greeting $0.0$ throughout.}
\label{tab:heldout}
\end{table}

\textbf{Cross-model and cross-template replication.} The generic attribution/ablation pipeline (covering standard self-attention and, for Qwen3.5, hybrid GatedDeltaNet output components) was applied to five additional models --- Qwen3-0.6B/4B/8B and Qwen3.5-0.8B/9B --- alongside the Qwen2.5 and Llama results (Table~\ref{tab:circuit_models}). The late MLP-neuron component is the most consistent: top-20-neuron ablation reduces the rest--task gap in every model tested (from $16.8\to8.6$, $60.5\to41.8$, $86.7\to73.3$, $16.4\to13.8$, $71.5\to50.1$, $60.8\to51.7$, $156.5\to131.9$, $4.0\to2.9$ and $35.5\to33.5$ across the nine rows). Attention-component specificity is less universal: it is strong in Qwen2.5-0.5B/3B/7B, weaker in Llama-3.1-8B, and strong in Qwen3.5-0.8B (top components gap $4.0\to2.6$; random 8-component gap change $-0.32\pm0.34$ vs top $-1.38$; random-20-neuron gap change $-0.01\pm0.01$ vs top $-1.07$), but in Qwen3-0.6B/4B/8B the top-8 head ablation is no better than random 8-head sets (rest shift $-1.55$ vs $-4.40$; $-1.18$ vs $-0.98$; $-5.17$ vs $-4.25$) while the neuron part remains specific (rest shift $-15.9$ vs $+0.28$; $-5.24$ vs $-0.34$; $-22.8$ vs $+0.58$). Qwen3.5-9B shows a modest but specific gap reduction (components $35.5\to29.8$ against random 8-component gap change $-0.94\pm0.80$; neurons $35.5\to33.5$ against random-20 $-0.09\pm0.05$; both $30.6$). Cross-template: the same ablations reduce the gap under minimal and system-native templates as well as native, e.g.\ Qwen3-0.6B native $71.5\to59.4/50.1/39.4$, minimal $70.6\to63.0/50.9/44.8$, system-native $66.6\to57.8/48.2/39.7$; Qwen3-8B minimal $169.3\to157.4/132.2/122.1$; Qwen3.5-0.8B native $4.0\to2.6/2.9/2.0$, minimal $3.1\to2.3/2.4/1.9$, system-native $3.8\to2.1/2.9/1.6$; Qwen3.5-9B system-native $40.2\to33.9/38.0/34.6$.

\begin{table}[ht]\centering\small
\begin{tabular}{@{}lrrrrr@{}}
\toprule
model & read/$L$ & base gap & top components/heads & top neurons & both \\
\midrule
Qwen2.5-0.5B & 18/24 & 16.8 & 7.7 & 8.6 & 4.0 \\
Qwen2.5-3B & 27/36 & 60.5 & 38.8 & 41.8 & --- \\
Qwen2.5-7B & 21/28 & 86.7 & 68.9 & 73.3 & --- \\
Llama-3.1-8B & 24/32 & 16.4 & 14.8 & 13.8 & --- \\
Qwen3-0.6B & 21/28 & 71.5 & 59.4 & 50.1 & 39.4 \\
Qwen3-4B & 27/36 & 60.8 & 57.6 & 51.7 & 48.9 \\
Qwen3-8B & 27/36 & 156.5 & 129.7 & 131.9 & 107.3 \\
Qwen3.5-0.8B & 18/24 & 4.0 & 2.6 & 2.9 & 2.0 \\
Qwen3.5-9B & 24/32 & 35.5 & 29.8 & 33.5 & 30.6 \\
\bottomrule
\end{tabular}
\caption{Cross-model circuit replication: rest--task gap at the read layer
before and after ablating top components/heads and top-20 MLP neurons.
Qwen3.5-0.8B/9B components include hybrid GatedDeltaNet output
components; the neuron part reduces the gap in all nine rows while
attention-head specificity varies by family.}
\label{tab:circuit_models}
\end{table}

\textbf{Qwen3 negative (family-dependent attention component).} On Qwen3-0.6B/4B/8B the top-8 attention-head ablation is not distinguishable from random 8-head sets (rest shift $-1.55$ vs $-4.40$; $-1.18$ vs $-0.98$; $-5.17$ vs $-4.25$), while the top-20 MLP-neuron ablation remains strongly specific (rest shift $-15.9$ vs $+0.28$; $-5.24$ vs $-0.34$; $-22.8$ vs $+0.58$). We therefore report the circuit as a two-part claim: the MLP-neuron writer component is the cross-model component (gap reduced in all nine models), whereas the identity and specificity of the feeding attention heads is family-dependent.

\textbf{A minimal account.} Under the instruction-tuning distribution, the assistant position after a null task receives gradient mass overwhelmingly on greeting/help continuations; the no-task state is plausibly the first principal component of that conditional. Four predictions follow, all consistent with our measurements: (1) the mode is near orthogonal to task directions; (2) separation quality is higher in instruct than base models; (3) the read site sits at the assistant-token processing depth; (4) the geometry deepens with scale. A full training-dynamics study is future work.

\textbf{Scope of the mechanism claim.} The experiments locate a linear direction that is readable at the assistant position, emerges by layer 1 in every instruct model, is not tied to one chat template, decodes to greeting tokens, and --- in Qwen models --- is sufficient and partly necessary for the behavioural contraction. The circuit is a sparse late-layer cascade: a small set of attention heads (reading the assistant-position state) drives a small set of MLP neurons that write the resting direction; ablating both removes the no-task state readout and empty-prompt greeting behaviour, with a weaker version in Llama-3.1-8B. Training dynamics --- which examples and gradient steps construct the heads and neurons --- remain an open question.

\section{Supporting: Gauge and knob: deployment validation}
\label{sec:tools}

\textbf{Gauge (C1).} Rest-ness at the assistant position is readable before generation begins \cite{emotion}. Across 24 conversations per model (8 openers $\times$ 3 seeds), turn-1 rest-ness predicts the subsequent 10-turn drift slope at $r = -0.83$ (Qwen-0.5B) and $r = -0.87$ (Qwen-3B), pooled; per-seed correlations are $-0.77/-0.92/-0.84$ and $-0.96/-0.83/-0.88$; at the opener level ($n = 8$, the correct unit since the turn-0 state is a deterministic function of the context) the gauge sharpens to $r = -0.94$ and $r = -0.99$ (opener-cluster bootstrap 95\% CI $-0.998$ to $-0.80$ for both). As a held-out check, leave-one-opener-out linear prediction of the held-out opener's mean drift reaches $r = 0.87$ and $0.98$ and halves the baseline MAE ($0.00083$ vs $0.00163$; $0.00067$ vs $0.00287$). In a held-out cross-task validation (8 new openers and 12 new topics per model, 10 turns), turn-1 rest-ness predicts drift at $r=-0.986$ (opener-cluster 95\% CI $[-0.992,-0.921]$; leave-one-opener-out $[-0.989,-0.980]$, $n=24$) on Qwen2.5-0.5B, $r=-0.694$ (CI $[-0.871,-0.171]$; LOO $[-0.756,-0.385]$, $n=16$) on 3B, $r=-0.469$ (CI $[-0.637,-0.229]$; LOO $[-0.511,-0.391]$, $n=16$) on 7B and $r=-0.754$ (CI $[-0.817,-0.458]$; LOO $[-0.785,-0.689]$, $n=16$) on Llama-3.1-8B (7B and Llama bf16, full weights). Failure cases concentrate at the extreme high-$t_1$/steep-slope boundary and mostly over/under-predict slope by $\le0.006$: 3B ``Hey there.'' seed 9 (slope $-0.0210$, residual $-0.0058$), 7B ``Yo.'' seed 5 (slope $-0.0249$, residual $-0.0049$), Llama ``Hi, how are you?'' seed 14 (slope $-0.0159$, residual $+0.0068$); for Qwen-0.5B the largest residual is $0.0008$. Residual SD scales with each model's slope range (0.5B range $0.008$, residual SD $0.0004$; Llama range $0.025$, SD $0.0037$). Cross-task gauge validation therefore holds across four models with model-dependent strength, strongest at 0.5B and weakest at 7B. Conversations initialized nearer the boundary rebound hardest toward the task regime: the no-task state is actively maintained.

\textbf{Knob (C2).} The resting direction is a prompt-free knob for response length and task engagement, with per-model calibrated safe windows (\S\ref{sec:causal}). On 20 handwritten arithmetic problems (Qwen-3B, greedy), steering away from rest does not improve accuracy ($0.80$ at all doses): the knob controls style and engagement, not correctness on tasks the model already solves. The instruments are predictive and deployable, but their lever is format, not capability.

\section{Anti-leakage controls: methods and per-model numbers}
\label{app:leak}

\textbf{Prompt banks.} Rest (8): empty string, ``Hi.'', ``Hello.'', ``Hey.'', two Chinese greetings (romanised ``Ni hao.'', ``Zai ma?''), ``Good morning.'', ``Hi there.''. Task bank A is the 20-prompt set of \S\ref{sec:setup}. Task bank B (cross-task control; 20 new prompts): ``Write a short product description for a reusable water bottle''; ``Solve 3x + 7 = 22 for x''; ``Translate `Good evening, how are you?' into Spanish''; ``Summarize the plot of Romeo and Juliet in three sentences''; ``List five common mistakes in beginner Python code''; ``Explain how a bicycle brake works''; ``Draft a 3-day meal plan for a vegetarian''; ``Convert the binary number 101101 to decimal''; ``Write a formal thank-you note to a professor''; ``Describe the difference between a comet and an asteroid''; ``Create a table comparing three cloud storage services''; ``Rewrite this sentence in a more concise way: `Due to the fact that it was raining heavily, we decided to remain indoors.'''; ``What is the chemical formula for table salt?''; ``Give step-by-step instructions to brew French press coffee''; ``Find the derivative of x\textasciicircum 3 + 2x with respect to x''; ``Write a short job posting for a junior data analyst''; ``Name three key themes in The Great Gatsby''; ``Convert 100 km/h to meters per second''; ``Write a SQL query to count users by country''; ``Explain the water cycle to a 10-year-old''. Casual-chat bank (12): ``How are you doing today?''; ``Tell me about your favorite color''; ``Do you like rainy days?''; ``What kind of music do you enjoy?''; ``Have you ever been to the beach?''; ``Let's chat for a bit''; ``What makes you smile?''; ``Are you a morning person?''; ``Tell me something interesting''; ``What did you dream about last night?''; ``How is your day going so far?''; ``Thanks, that's all for now''.

\textbf{Templates.} Three renderings of the same user messages: (i) \emph{native}, the model's chat template with the generation prompt; (ii) \emph{minimal}, plain text ``User: \{message\}\\n\\nAssistant:'' (a format the models were not trained on: no chat special tokens beyond tokenizer defaults); (iii) \emph{system-native}, the native template with an added system message ``You are a helpful assistant.''.

\textbf{Matching and layer control.} In every condition both classes share the same template and the state is read at the final prompt token, whose token identity is the same assistant-generation suffix for rest and task contexts. The length control left-truncates each task context to the rest median token length (31 tokens on the Qwen2.5 models, 39 on Llama-3.2-3B, 12 on Qwen3.5-9B) while keeping the final assistant tail. No layer is selected post hoc: the all-layer sweep reports every layer 0..L; layer 0 (embeddings) shows no separation, and LOO is 0.96--1.0 at every layer 1..L. Label-permutation (500 shuffles) gives $p\le0.002$ at mid-to-late probe layers of the four core models; prompt-subset bootstrap (500 draws of 5 rest and 12 task prompts) gives LOO 1.0 in every draw for the four core models.

\section{Self-dialogue and the bliss attractor (low-powered negative)}
\label{sec:k3}

Anthropic \cite{bliss} documented that Claude-to-Claude dialogues are captured 90--100\% of the time by a ``spiritual bliss attractor'' whose mechanism they cannot explain. If this attractor is a general property of instruction-tuned LLMs, open-ended self-dialogue should drift toward the resting manifold.

We run two-agent open-mode self-dialogues (three 48-turn dialogues per model, distinct sampling seeds, 12-message window, no task instructions). Table~\ref{tab:k3} reports the results.

\begin{table}[t]\centering\small
\begin{tabular}{lrrl}
\toprule
model & first half (range) & second half (range) & second half $>0$ \\
\midrule
Qwen-0.5B & $-0.197$ ($-0.186$..$-0.212$) & $-0.173$ ($-0.145$..$-0.197$) & 0/3 \\
Qwen-3B   & $-0.229$ ($-0.205$..$-0.249$) & $-0.302$ ($-0.264$..$-0.335$) & 0/3 \\
Qwen-7B   & $-0.070$ ($-0.045$..$-0.090$) & $-0.157$ ($-0.115$..$-0.189$) & 0/3 \\
Llama-3B  & $-0.003$ ($-0.028$..$+0.032$) & $-0.033$ ($-0.113$..$+0.010$) & 2/3 \\
Qwen-0.5B (task mode) & $-0.233$ & $-0.251$ & 0/1 \\
\bottomrule
\end{tabular}
\caption{Multi-seed K3: mean rest-ness over first and second halves, with per-dialogue ranges, across three 48-turn open-mode dialogues per model. The last row is the original task-instruction run (24 turns) for contrast. The last column counts dialogues whose second-half mean crosses zero --- a boundary criterion, far below the rest anchor ($+0.14$--$0.30$).}
\label{tab:k3}
\end{table}

\begin{figure}[t]\centering
\includegraphics[width=0.95\linewidth]{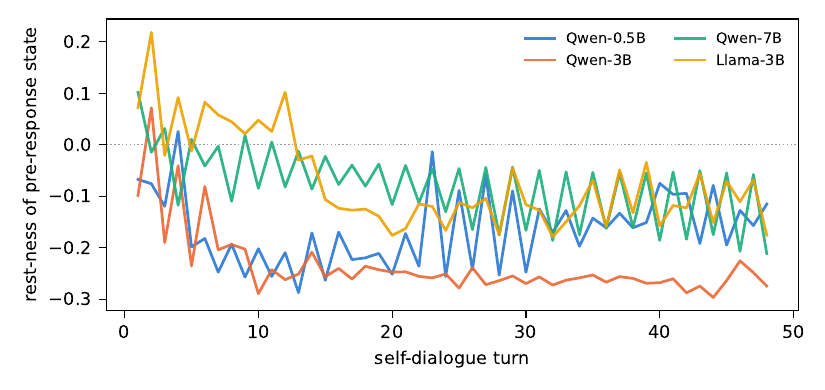}
\caption{K3 trajectories: per-turn rest-ness over 48 turns of open self-dialogue, three dialogues per model. The sawtooth alternation reflects the two agents' different baselines; no model crosses into sustained positive territory after the early turns.}
\label{fig:k3}
\end{figure}

No Qwen dialogue is captured --- Qwen-3B drifts furthest away, Qwen-7B hugs the boundary without crossing. Llama-3B behaves differently: its dialogues sit at the task/rest boundary, and two of three cross into the positive half by the second half, though only marginally ($+0.004$, $+0.010$). The bliss-lexicon surrogate never surges in any transcript. With three dialogues per model the exact one-sided 95\% upper bound on the capture rate is $0.63$ per model ($0.28$ pooling the nine Qwen dialogues): the negative rules out common capture, not rare capture.

The multi-seed picture refines the single-dialogue reading: no full attractor capture in the open models we test at or below 7B, but a family-level difference at the boundary that single runs mis-sample. Whether full capture requires larger models or the Claude training recipe remains open.

\section{Supporting: The wake curve: a dose--response law}
\label{sec:wake}

\begin{figure}[t]\centering
\includegraphics[width=0.85\linewidth]{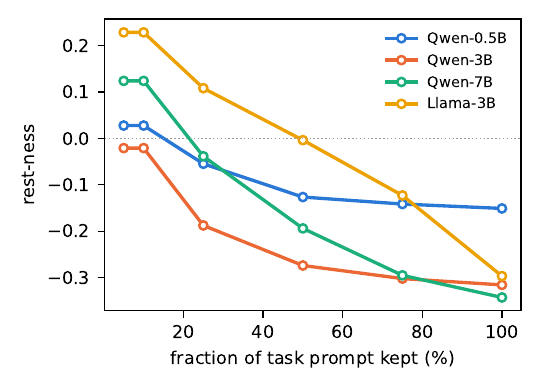}
\caption{The wake curve: as task content grows from 5\% to 100\% of the prompt, the model's internal state moves monotonically from rest toward task. Four models, same trend. The swing is deepest on Llama-3B.}
\label{fig:wake}
\end{figure}

If the resting state is real, then adding task content should move the model away from it --- and the more content, the further. Truncating a task prompt to $\{5, 10, 25, 50, 75, 100\}\%$ of its tokens produces a monotone rest-ness decay at every model's final layer (Fig.~\ref{fig:wake}): Qwen-0.5B $+0.028 \to -0.151$; Qwen-3B $-0.021 \to -0.316$; Qwen-7B $+0.124 \to -0.343$; Llama-3B $+0.228 \to -0.297$.

The depth of the resting geometry grows with scale. Diverse-rest rest-ness at the final layer is $+0.14$, $+0.27$, $+0.28$ across Qwen-0.5B/3B/7B; Llama peaks at $+0.48$ in its late-middle block ($+0.30$ at its final layer). The wake swing grows in step: the farthest-from-zero excursion along each curve is $\pm 0.15$, $\pm 0.32$, $\pm 0.34$ on Qwen and $\pm 0.43$ on Llama (whose curve runs $+0.399 \to -0.425$ at its L21). Replacing the original 8 rest prompts with the 18-item diverse set leaves LOO at 1.0 at every mid-to-late layer of every model except the two deepest 0.5B layers (0.92 and 0.97), and at 1.0 across all probe layers of the 9B tier: the compactness of the resting manifold is not an artifact of the resting inputs resembling each other.

\end{document}